\documentclass[11pt]{article}

\usepackage[preprint]{acl}

\usepackage{times}
\usepackage{latexsym}
\usepackage[T1]{fontenc}
\usepackage[utf8]{inputenc}
\usepackage{microtype}
\usepackage{inconsolata}
\usepackage{graphicx}
\usepackage{amsmath}
\usepackage{amssymb}
\usepackage{booktabs}
\usepackage{multirow}
\usepackage{tabularx}
\usepackage{subcaption}
\usepackage[table]{xcolor}

\definecolor{tblhl}{HTML}{EBF4F8}
\definecolor{tblwarn}{HTML}{FDF2EE}

\title{Capable Yet Inaccessible: Strategy Collapse in Multi-Strategy \\ Large Language Model Reasoning}

\author{
    Sunbowen Li\textsuperscript{\rm 1},
    Dandan Song\textsuperscript{\rm 1}\thanks{Corresponding author},
    Yinuo Ge\textsuperscript{\rm 1},
    Haopeng Li\textsuperscript{\rm 1}, \\
   \bfseries Jingxuan Li\textsuperscript{\rm 1},
    Qiaohan Wang\textsuperscript{\rm 1},
    Xuanning Cao\textsuperscript{\rm 2}  \\ \\
    \textsuperscript{\rm 1}Beijing Institute of Technology,
    \textsuperscript{\rm 2}University of Science and Technology of China
}

\begin{document}
\maketitle

\begin{abstract}
Large language models (LLMs) are often trained on diverse reasoning trajectories to solve problems with multiple strategies. Yet without explicit instructions, models frequently exhibit \emph{strategy collapse}, repeatedly relying on one strategy even when they can execute another if prompted. We study this gap between execution capability and autonomous choice in verifiable symbolic search (breadth-first vs.\ depth-first) and in natural-language Euclidean geometry (synthetic vs.\ coordinate proofs). In symbolic search, a prompt-trained model solves 98\% of problems without prompts yet never autonomously covers both strategies on the same problem, despite executing the neglected strategy more accurately when prompted. Controlled interventions trace this gap to the first step where the strategies diverge: guiding that single legal step without prompts substantially restores neglected-strategy execution (up to 95.9\%), and supervising this early fork restores dual-strategy coverage to 86\%--88\% across training seeds, while revealing trade-offs with tagged execution. In geometry, where coordinate proofs dominate training length and reliability, omitting training prompts intensifies coordinate concentration (57\% to 87\%) and forcing mixed strategies lowers accuracy under equal compute. Overall, autonomous accessibility is distinct from execution capability: unlocking diverse reasoning requires supervising early branching decisions, while turning diversity into test-time gains requires reliable, complementary strategies. The symbolic experiment environment is available at \url{https://github.com/Bowen1911/Symbolic_graph_env}.
\end{abstract}
\section{Introduction}
\label{sec:introduction}

Fine-tuning large language models (LLMs) on heterogeneous reasoning trajectories aims to improve generalization and output diversity \citep{gandhi2024stream,wu2026mode,fan2026learning}.
Yet high task accuracy does not guarantee strategy diversity and can mask severe strategy collapse: under free sampling, a model may repeatedly rely on one strategy even when it can reliably execute another on the same problems.
Separating \textbf{execution capability} from \textbf{autonomous accessibility} is therefore essential for test-time scaling and post-training.

\begin{figure}[t]
    \centering
    \includegraphics[width=\linewidth]{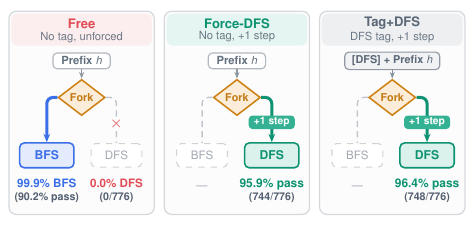}
    \caption{First-branch routing and single-step DFS recovery on the same Mixed+label checkpoint. Without strategy tags (Free), the model defaults to BFS. Prefilling a single legal DFS step without a tag (Force-DFS) unlocks autonomous pure-DFS completion at 95.9\%, matching prompted Tag+DFS.}
    \label{fig:first-branch}
\end{figure}

Both theoretically and empirically, guiding reasoning with explicit strategy tags, as in ModC \citep{wu2026mode} and prefix-conditioned supervised fine-tuning \citep{fan2026learning}, substantially improves test-time scaling by allocating samples across modes.
In realistic inference, however, it is difficult to assign strategy tags to every problem in advance, raising the question of how a tag-trained model (Mixed+label) behaves without tags.
Evaluating fixed weights in a verifiable symbolic graph-search environment pairing breadth-first search (BFS) and depth-first search (DFS) trajectories \citep{prior2026multistrategy}, we find that unlabeled sampling solves 98.0\% of 200 held-out problems yet achieves 0/200 dual-strategy coverage (zero pure DFS solutions), whereas explicit BFS/DFS prompting on the same weights raises coverage to 189/200 with higher DFS than BFS accuracy.

This gap raises three questions: where do strategy choice and execution diverge, how can autonomous access be restored without full retraining, and when do these dynamics shift in natural language?
As shown in Figure~\ref{fig:first-branch}, collapse concentrates at the first distinguishing branch, where BFS and DFS first diverge from an identical valid prefix: unlabeled continuations almost always pick BFS, yet prefilling one legal DFS action without tags restores pure DFS execution to 95.9\%, matching tagged prompting.
Supervising unlabeled prefixes through this first fork during brief continuation training restores dual-strategy coverage to 86.0\%, whereas masking only that fork event leaves coverage at 0\%.

To test these dynamics in natural language, we construct a dual-solution Euclidean geometry suite pairing synthetic (pure geometric) and coordinate-based proofs, and fine-tune Qwen3-8B with and without strategy tags.
Unlike balanced symbolic search, coordinate proofs here dominate training length (65.1\% of supervised tokens) and are far more reliable.
Under this asymmetry, training labels have the opposite effect: omitting tags raises unlabeled coordinate selection from 57.0\% to 87.0\%, and mixing strategy prompts under an equal token budget lowers pass rate by diverting budget to weaker synthetic attempts.
Explicit labels thus suppress autonomous diversity under balanced supervision yet protect weaker minority strategies under asymmetry, and diversity aids test-time accuracy only when alternative strategies are reliable and complementary.

Our contributions are threefold:
\begin{itemize}\setlength{\itemsep}{1pt}\setlength{\parskip}{0pt}
    \item We measure the gap between autonomous strategy use and prompted execution on the same checkpoint.
    \item We localize collapse to the first distinguishing branch via single-step legal interventions, showing that one branch action substantially restores prompt-free execution while revealing when prompt tags still matter downstream.
    \item We show that supervising unlabeled first-branch choices suffices to restore dual-strategy coverage alongside seed-dependent tagged trade-offs, while geometry experiments reveal when strategy asymmetry reverses label and equal-budget effects.
\end{itemize}

\section{Related Work}
\label{sec:related-work}

\paragraph{Diversity collapse and test-time scaling.}
Repeated sampling and compute-optimal search scale Pass@$k$ only when a model can sample diverse valid solutions under a fixed budget \citep{brown2024large,snell2024scaling}.
Yet post-training often narrows output diversity and induces entropy collapse even while maintaining or raising Pass@1 \citep{kirk2024understanding,yue2025does,cui2025entropy}.
To counter mode collapse, Verbalized Sampling \citep{zhang2026verbalized} elicits latent diversity via prompting, while multi-strategy training methods condition on explicit modes (ModC; \citealp{wu2026mode}), response-specific prefixes (P-SFT; \citealp{fan2026learning}), or global forking tokens (SSFT/GFPO; \citealp{jia2026training}).
We complement these approaches by separating same-weight execution capability from autonomous unlabeled accessibility, and by showing when supervision asymmetry reverses label effects and equal-budget gains.

\paragraph{Early-token routing and critical reasoning steps.}
Alignment analyses show that post-training distribution shifts concentrate heavily in early framing tokens rather than deep execution knowledge \citep{lin2023unlocking}, and that prefilling a few initial tokens can bypass shallow behavioral routing to unlock suppressed continuations \citep{qi2024safety}.
In reasoning trajectories, \citet{bogdan2025thought} use counterfactual interventions to identify pivotal planning steps, while \citet{wang2025beyond}, \citet{ruan2025enhancing}, and GPO \citep{yu2026gpo} show that a small subset of high-entropy or critical tokens drives post-training gains.
We provide a causal single-step localization in verifiable search: prefilling one legal branch action recovers prompt-free execution, and token-matched controls confirm that supervising unlabeled prefixes through this first fork rather than later non-branch tokens restores coverage.

\begin{figure*}[t]
    \centering
    \includegraphics[width=\textwidth]{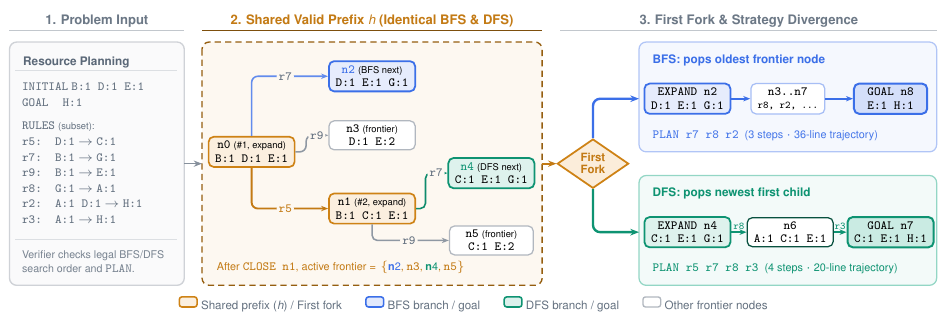}
    \caption{Symbolic resource-planning environment and first distinguishing fork. Given an initial inventory and conversion rules (left), BFS and DFS share the same valid prefix $h$ expanding \texttt{n0} and \texttt{n1} (center) before diverging at the first fork (right), where BFS expands the oldest frontier node \texttt{n2} and DFS expands the newest first child \texttt{n4}. Full paired trajectories and the state graph appear in Appendix Figures~\ref{fig:symbolic-qa-example}--\ref{fig:env-graph}.}
    \label{fig:symbolic-env}
\end{figure*}

\paragraph{Multi-strategy symbolic and geometric reasoning.}
Combining language models with explicit BFS or DFS search has been explored via Tree of Thoughts \citep{yao2023tree} and trajectory fine-tuning in Stream of Search \citep{gandhi2024stream} and Searchformer \citep{lehnert2024searchformer}.
\citet{prior2026multistrategy} formulate heterogeneous SFT as a latent strategy mixture with prefix-conditioned posteriors, introduce the symbolic resource-planning environment and paired Mixed/Mixed+label baselines, and study local repair of state-tracking errors.
Beyond symbolic search, Euclidean plane geometry provides a natural-language contrast between synthetic geometric proofs \citep{trinh2024solving} and analytic coordinate derivations, allowing us to test how corpus and reliability asymmetry reshape strategy collapse and equal-budget scaling.


\section{Experimental Setup}
\label{sec:setup}

\subsection{Measuring Strategy Collapse}
\label{sec:operationalization}

We evaluate each model on the same problems with and without strategy tags, splitting tagged attempts evenly between the two strategies.
We call it strategy collapse when a model rarely uses a strategy on its own despite executing it when prompted.
Dual-strategy coverage (Cov.@$k$) is the fraction of problems for which $k$ samples include at least one verified pure-strategy solution under each strategy, and Joint Pass@$k$ is the fraction with at least one sample whose reasoning trajectory and final plan or answer are both valid.

In symbolic search, BFS and DFS often share an identical valid prefix $h$ before first choosing different legal actions at a first distinguishing branch (Figure~\ref{fig:symbolic-env} and Appendix Figure~\ref{fig:symbolic-qa-example}).
Let $P_h$ denote the model's unlabeled continuation probabilities given $h$, and let $A$ be its next action.
Any verified pure-$z$ solution (event $J_z$) must take action $a_z$ at this fork, so whenever $P_h(A=a_z)>0$,
\begin{equation}
    \begin{aligned}
        P_h(J_z) &= P_h(A=a_z)\,P_h(J_z \mid A=a_z) \\
                 &= \rho_z(h)\,e_z(h),
    \end{aligned}
    \label{eq:entry-exec}
\end{equation}
where $\rho_z(h)$ is the entry probability and $e_z(h)$ is the conditional execution rate, so strategy $z$ cannot succeed freely whenever $\rho_z(h)=0$.
We estimate $\rho_z(h)$ from free rollouts and measure $e_z(h)$ by appending $a_z$ to $h$ and letting the model complete the rest (Figure~\ref{fig:first-branch}); Appendix~\ref{app:theory} extends this to multi-token actions.

\subsection{Symbolic Search}
\label{sec:symbolic-setup}

\paragraph{Environment, models, and sampling.}
We adopt the resource-planning environment of \citet{prior2026multistrategy}, where conversion rules turn an initial inventory into one meeting a goal (Figure~\ref{fig:symbolic-env}).
Starting from root state \texttt{n0}, each step pops a frontier node via \texttt{EXPAND}, applies every applicable rule in index order to mark unseen states as \texttt{NEW} or visited states as \texttt{DUP}, and commits the node via \texttt{CLOSE} until reaching a \texttt{GOAL}, followed by a final \texttt{PLAN}.
BFS always expands the oldest waiting node, whereas DFS expands the first newly added child of the most recently expanded node.
A deterministic verifier replays the trajectory under BFS and DFS orders and separately checks that \texttt{PLAN} executes legally to a goal; joint success requires both checks, and a trajectory counts as pure BFS or pure DFS only if it matches exclusively that order (Appendix~\ref{app:w1-s1} and Appendix Table~\ref{tab:search-event-semantics}).
A deterministic solver generates paired BFS and DFS trajectories for 20K training problems (40K trajectories total).
Our two starting Qwen3-4B-Base checkpoints \citep{yang2025qwen3technicalreport} undergo identical full-parameter supervised fine-tuning (SFT) on these same 40K trajectories, differing only in prompt conditioning: Mixed uses unlabeled prompts, whereas Mixed+label prepends \texttt{STRATEGY BFS} or \texttt{STRATEGY DFS} (Appendix Table~\ref{tab:w1-baseline}).
On 200 held-out problems, we compare eight unlabeled rollouts from Mixed+label against four rollouts per tag on the same weights and eight unlabeled rollouts from Mixed, and replay them under 16K--512K token budgets (Appendix Figure~\ref{fig:s1-budget}).

\paragraph{First-branch intervention.}
Of the 200 held-out problems, 194 reach a legal distinguishing fork from a shared valid prefix $h$.
Starting from the unlabeled problem and $h$, we draw four continuations per problem across five conditions: Free lets the model choose at the fork on its own; Force-BFS and Force-DFS prefill one legal BFS or DFS \texttt{EXPAND} step without a tag before autonomous completion; and Tag+BFS and Tag+DFS apply the same one-step prefill with the matching prompt tag (Figure~\ref{fig:first-branch}).
We score strict pure-strategy joint success and track whether completions make at least one later autonomous distinguishing choice, with equal-length controls in Appendix~\ref{app:s2-controls}.

\paragraph{Branch-localized continuation SFT.}
Starting from Mixed+label, we continue full-parameter SFT for 32 steps on 1,024 problems using shared labeled replay data.
Labeled-Only uses that labeled data alone, while token-matched controls add unlabeled paired trajectories under binary loss masks that keep full sequences in context (Appendix~\ref{app:s3-mask} and Appendix Figure~\ref{fig:branch-schematic}): +Full-Trajectory supervises entire trajectories, +First-Branch supervises prefix $h$ through the first fork, +Prefix-Only relocates only the 7.4\% first-fork tokens to non-branch windows, and +Non-Branch supervises only later non-branch windows.
We measure both unlabeled dual-strategy coverage and accuracy under BFS and DFS tags.
When tagged accuracy drops, we further compare free versus forced first-branch choice on the 194 problems to separate first-fork misrouting from weaker execution afterward.

\begin{table*}[t]
    \centering
    \small
    \renewcommand{\arraystretch}{1.15}\setlength{\tabcolsep}{4pt}
    \begin{tabularx}{\textwidth}{@{}Xrrrrrrr@{}}
        \toprule
        & \multicolumn{2}{c}{\textbf{Per-Problem (/200)}} & \multicolumn{5}{c}{\textbf{Per-Trajectory (/1,600)}} \\
        \cmidrule(lr){2-3} \cmidrule(lr){4-8}
        \textbf{Checkpoint (Inference)} & \textbf{Cov.@8} & \textbf{Joint Pass@8} & \textbf{Joint Pass} & \textbf{Pure BFS} & \textbf{Pure DFS} & \textbf{Trunc.} & \textbf{Mean Tok.} \\
        \midrule
        \rowcolor{tblwarn}
        Mixed+label (8 Unlabeled)    & \textbf{0} (0.0\%)    & 196 (98.0\%)  & 1,395 & 1,347 & \textbf{0} & 0 & 2,986 \\
        \rowcolor{tblhl}
        Mixed+label (4 BFS + 4 DFS)  & \textbf{189} (94.5\%) & 200 (100.0\%) & 1,460 & 680   & 732        & 1 & 2,061 \\
        Mixed (8 Unlabeled)          & 184 (92.0\%)          & 200 (100.0\%) & 1,466 & 676   & 742        & 1 & 2,105 \\
        \bottomrule
    \end{tabularx}
    \caption{Same-weight autonomous collapse vs.\ external label scheduling on 200 symbolic problems (8 samples per problem). The top two rows use identical Mixed+label weights; 48 passing unlabeled trajectories do not follow a single pure strategy (paired CIs in Appendix~\ref{app:w1-s1}).}
    \label{tab:s1}
\end{table*}

\begin{table*}[t]
    \centering
    \small
    \renewcommand{\arraystretch}{1.15}\setlength{\tabcolsep}{5pt}
    \begin{tabularx}{\textwidth}{@{}Xllrrrrr@{}}
        \toprule
        & & & \multicolumn{5}{c}{\textbf{Outcomes Across 776 Continuations (194 Problems $\times$ 4)}} \\
        \cmidrule(lr){4-8}
        \textbf{Condition} & \textbf{Prompt Tag} & \textbf{1st-Branch Prefill} & \textbf{Joint Pass} & \textbf{Pure BFS} & \textbf{Pure DFS} & \textbf{Pure DFS (+post)} & \textbf{Trunc.} \\
        \midrule
        Free      & None    & None       & 700 (90.2\%) & 700 (90.2\%) & 0 (0.0\%)            & 0 (0.0\%)            & 1 \\
        Force-BFS & None    & 1 BFS step & 701 (90.3\%) & 701 (90.3\%) & 0 (0.0\%)            & 0 (0.0\%)            & 1 \\
        \rowcolor{tblhl}
        Force-DFS & None    & 1 DFS step & 747 (96.3\%) & 0 (0.0\%)    & \textbf{744 (95.9\%)} & \textbf{720 (92.8\%)} & 0 \\
        Tag+BFS   & BFS tag & 1 BFS step & 702 (90.5\%) & 702 (90.5\%) & 0 (0.0\%)            & 0 (0.0\%)            & 0 \\
        Tag+DFS   & DFS tag & 1 DFS step & 748 (96.4\%) & 0 (0.0\%)    & 748 (96.4\%)         & 724 (93.3\%)         & 0 \\
        \bottomrule
    \end{tabularx}
    \caption{Five-condition first-branch intervention on 194 eligible symbolic problems (4 continuations per problem). +post further requires the model to make at least one more autonomous DFS branching decision after the single prefilled step (full paired contrasts in Appendix Table~\ref{tab:s2-length}).}
    \label{tab:s2}
\end{table*}

\subsection{Euclidean Geometry}
\label{sec:math-setup}

To examine free-form natural-language reasoning where a model can switch methods mid-proof, we synthesize 200 Euclidean geometry test problems that each admit both a synthetic and a coordinate-based proof.
Using Qwen3.8-27B, we distill 6,585 verified training trajectories from 439 MATH problems \citep{hendrycks2021measuring} with balanced trajectory counts across methods, 115 dual-solution problems, and 65.1\% of supervised tokens in coordinate proofs.
We evaluate the official post-trained Qwen3-8B checkpoint (Official), tagged and untagged checkpoints fine-tuned from it (Post-Tagged and Post-Untagged), and two matching base-initialized controls (Base-Tagged and Base-Untagged) under synthetic, coordinate, and unlabeled prompts; Appendix~\ref{app:math-details} details training and YaRN-4 decoding \citep{peng2026yarn}.

GPT-6.1-Terra grades answers and derivations, GPT-6.2-sol (Sol) labels the initial method on all visible trajectories and the final method on format-complete responses, and GPT-6.2-Astra audits a subset (Appendix~\ref{app:math-diagnostics}).
Because unequal completion rates and mid-proof switches can both skew completed outputs, we track the coordinate-proof proportion across three stages: let $r$ be the initial proportion across all visible trajectories, $s$ the shift when restricting to format-complete responses, and $t$ the net shift from initial to final method within complete responses.
Together, they decompose the final coordinate-proof proportion $p_f$ and its change $\Delta p_f$ between any two models:
\begin{equation}
    p_f = r + s + t, \quad \Delta p_f = \Delta r + \Delta s + \Delta t.
    \label{eq:math-decomp}
\end{equation}
Across both domains, we compute 95\% confidence intervals from 10K problem-level paired bootstrap resamples, stratified by difficulty for geometry.

\section{Symbolic Experimental Results}
\label{sec:symbolic-results}

\subsection{Autonomous Collapse vs.\ External Scheduling}
\label{sec:s1}

Table~\ref{tab:s1} shows that high accuracy can mask total autonomous strategy collapse on fixed weights.
Under unlabeled sampling, Mixed+label achieves 98.0\% Joint Pass@8 without truncations yet attains 0/200 dual-strategy coverage: every pure-strategy solution follows BFS, with zero pure DFS trajectories.
Applying external strategy tags to the exact same checkpoint restores coverage to 189/200 (94.5\%) and brings Joint Pass@8 to 100.0\%.

Two controls rule out straightforward alternative explanations.
First, the model does not avoid DFS because DFS is harder to execute: under external scheduling, conditional pure DFS accuracy actually exceeds BFS (91.5\% vs.\ 85.0\%).
Second, collapse is not a consequence of length limits or sampling budgets.
Unlabeled Mixed+label in fact generates substantially longer trajectories than scheduled inference because BFS explores wider frontiers; equal-budget replay confirms a wide coverage gap already at 16K tokens per problem (Appendix Figure~\ref{fig:s1-budget}).
Under the same unlabeled prompts, Mixed, trained without tags, reaches 92.0\% dual-strategy coverage.
Beyond our primary seed 17 checkpoint, this autonomous access gap replicates on 200 fresh problems across two additional independently trained checkpoints (seeds 23 and 41; Appendix Table~\ref{tab:s1-multiseed}): both yield 0/200 unlabeled coverage while 4+4 tagged scheduling restores 193/200 and 196/200 (and random per-sample tagging reaches 191/200 and 192/200).
Notably, the two seeds collapse in opposite directions, with seed 41 defaulting to BFS and seed 23 defaulting to DFS, confirming that collapse reflects symmetry breaking rather than an inherent preference for BFS.

\begin{table*}[t]
    \centering
    \small
    \renewcommand{\arraystretch}{1.15}\setlength{\tabcolsep}{4.5pt}
    \begin{tabularx}{\textwidth}{@{}Xrrrrr@{}}
        \toprule
        & \multicolumn{3}{c}{\textbf{Unlabeled Eval (/200 \& /1,600)}} & \multicolumn{2}{c}{\textbf{Conditional Eval (/800)}} \\
        \cmidrule(lr){2-4} \cmidrule(lr){5-6}
        \textbf{Continuation Regime} & \textbf{Cov.@8} & \textbf{Pass@8} & \textbf{1st Fork (B / D)} & \textbf{Tagged BFS} & \textbf{Tagged DFS} \\
        \midrule
        Init. (Starting Mixed+label)       & 0 (0.0\%)             & 196 (98.0\%)  & 1,541 / 0  & 680 (85.0\%) & 732 (91.5\%) \\
        Labeled-Only                       & 0 (0.0\%)             & 196 (98.0\%)  & 1,536 / 0  & 680 (85.0\%) & 725 (90.6\%) \\
        +Full-Trajectory                        & 130 (65.0\%)          & 200 (100.0\%) & ---        & 605 (75.6\%) & 729 (91.1\%) \\
        \rowcolor{tblhl}
        +First-Branch (Prefix + 1st fork)  & \textbf{172 (86.0\%)} & 200 (100.0\%) & 724 / 817  & 650 (81.3\%) & 734 (91.8\%) \\
        \rowcolor{tblwarn}
        +Prefix-Only (Prefix, fork masked) & \textbf{0 (0.0\%)}    & 196 (98.0\%)  & 1,540 / 0  & 677 (84.6\%) & 729 (91.1\%) \\
        \rowcolor{tblwarn}
        +Non-Branch (Non-branch windows)   & \textbf{0 (0.0\%)}    & 195 (97.5\%)  & 1,539 / 0  & 678 (84.8\%) & 729 (91.1\%) \\
        \bottomrule
    \end{tabularx}
    \caption{32-step continuation SFT on 200 symbolic problems (8 unlabeled, 4 per-strategy tagged; truncations $\le 1$). \textbf{1st Fork (B / D)} counts first distinguishing BFS / DFS choices on unlabeled trajectories reaching a legal fork. Full supervision matching and paired bounds appear in Appendix~\ref{app:s3-mask}.}
    \label{tab:s3}
\end{table*}

\begin{figure*}[t]
    \centering
    \begin{subfigure}[b]{0.52\textwidth}
        \centering
        \includegraphics[width=\linewidth]{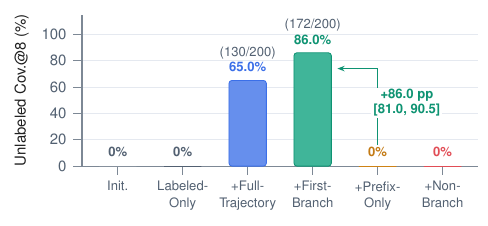}
        \caption{Unlabeled dual-strategy Cov.@8 across checkpoints.}
        \label{fig:s3-mitigation-a}
    \end{subfigure}
    \hfill
    \begin{subfigure}[b]{0.45\textwidth}
        \centering
        \includegraphics[width=\linewidth]{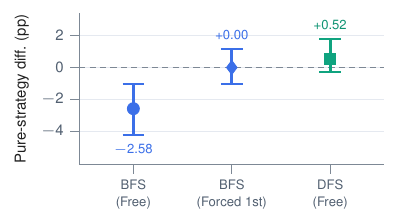}
        \caption{Conditional execution (+First-Branch vs.\ +Prefix-Only).}
        \label{fig:s3-mitigation-b}
    \end{subfigure}
    \caption{Coverage recovery and conditional execution across 32-step continuation SFT. Panel~(a) shows unlabeled Cov.@8 on the 200 symbolic problems across the six checkpoints in Table~\ref{tab:s3}. Panel~(b) compares +First-Branch against +Prefix-Only on the 194-problem tagged intervention under free routing (Free) and a forced legal BFS first action (Forced 1st), with paired 95\% bootstrap CIs.}
    \label{fig:s3-mitigation}
\end{figure*}

\subsection{First-Branch Localization and Execution Recovery}
\label{sec:s2}

Knowing that the same weights retain strong DFS competence when tagged, we next ask where along an unlabeled trajectory DFS vanishes.
Replaying the 1,600 unlabeled Mixed+label trajectories from Table~\ref{tab:s1} shows that, in this search task, unlabeled trajectories already commit exclusively to BFS at the earliest distinguishing branch: 1,542 trajectories (96.4\%) reach a legal first fork, where 1,541 choose BFS, 0 choose DFS, and 1 emits an illegal action, while the remaining 58 finish before any fork or err earlier; these first-fork counts appear in the Init.\ row of Table~\ref{tab:s3} and are detailed in Appendix~\ref{app:s3-mask}.
Offline replay of historical validation outputs confirms the same pattern (Appendix Table~\ref{tab:s2-offline}): whereas Mixed and tagged Mixed+label split evenly between BFS and DFS at the earliest distinguishing expansion, removing tags from Mixed+label routes every determinable trajectory to BFS immediately.
Yet offline observation alone cannot establish whether the model merely favors BFS at the initial fork or requires persistent prompt conditioning to sustain DFS thereafter.

Table~\ref{tab:s2} and Figure~\ref{fig:first-branch} resolve this question causally via online single-step intervention.
From an identical shared valid prefix, unlabeled Free continuations select BFS almost deterministically and never complete pure DFS.
Conditioning on just one legal DFS expansion without any prompt tag (Force-DFS) restores pure DFS joint success to 95.9\%.
Importantly, this recovery reflects genuine downstream execution rather than a one-step shortcut: 92.8\% of continuations proceed to make at least one subsequent distinguishing DFS decision autonomously.
Crucially, Force-DFS closely matches prompted Tag+DFS on both endpoints, differing by only $-0.52$ pp, and the same holds on the 112 problems with equal-length actions (Appendix Table~\ref{tab:s2-length}).

The same single-step recovery holds on 193 naturally reached model prefixes (94.0\% pure DFS vs.\ 94.9\% tagged) and on the BFS-collapsed seed 41 (94.1\% vs.\ 94.3\%; Appendix Table~\ref{tab:s2-replication}).
On the DFS-collapsed seed 23, however, prefilling one legal BFS step recovers 66.4\% pure BFS on teacher prefixes and 66.6\% on natural prefixes, trailing tagged BFS at 88.0\% and 88.5\% because roughly a quarter of untagged continuations drift out of BFS at later forks (190/792 and 186/784 vs.\ 0 when tagged).
In this symbolic search setting, the earliest distinguishing fork thus acts as the initial entry gate in both directions, yet seeds 41 and 23 show that collapse is not always confined to one step: one DFS step sustains prompt-free DFS, whereas recovering BFS from a DFS-collapsed model still benefits from prompt tags at later forks.

\subsection{First-Branch Continuation SFT and Execution Trade-offs}
\label{sec:s3}

\begin{table*}[t]
    \centering
    \footnotesize
    \renewcommand{\arraystretch}{1.15}\setlength{\tabcolsep}{3.5pt}
    \begin{tabularx}{\textwidth}{@{}Xrrrrr@{}}
        \toprule
        & \multicolumn{3}{c}{\textbf{Unlabeled Coord.-Proof Prop.}} & \multicolumn{2}{c}{\textbf{Untagged $-$ Tagged (pp, 95\% CI)}} \\
        \cmidrule(lr){2-4} \cmidrule(lr){5-6}
        \textbf{Stage / Component} & \textbf{Official} & \textbf{Post-Tagged} & \textbf{Post-Untagged} & \textbf{Primary (Sol)} & \textbf{Audit (Astra)} \\
        \midrule
        \rowcolor{tblhl}
        All visible: initial (\%)       & 49.0\% (98/200) & 57.0\% (114/200) & \textbf{87.0\%} (174/200) & \textbf{$+30.0$} $[23.0, 37.0]$ & $+31.5$ $[24.5, 38.5]$ \\
        \quad Completion selection (pp) & $+1.4$          & $+17.6$          & $+10.0$                   & $-7.6$ $[-17.6, 2.2]$           & $-9.1$ $[-19.3, 0.9]$ \\
        Completed: initial (\%)         & 50.4\%          & 74.6\% (47/63)   & 97.0\% (64/66)            & $+22.4$                         & --- \\
        \quad Net strategy shift (pp)   & $+9.9$          & $+6.4$           & $+3.0$                    & $-3.3$ $[-15.7, 8.9]$           & $-3.3$ $[-14.8, 8.2]$ \\
        \rowcolor{tblhl}
        Completed: final (\%)           & 60.3\%          & 81.0\% (51/63)   & \textbf{100.0\%} (66/66)  & \textbf{$+19.0$} $[9.8, 29.1]$  & --- \\
        \bottomrule
    \end{tabularx}
    \caption{Unlabeled trajectory routing decomposition on 200 geometry problems (Qwen3-8B). \textbf{Primary (Sol)} uses GPT-6.2-sol as the primary annotator; \textbf{Audit (Astra)} substitutes all valid independent GPT-6.2-Astra audits.}
    \label{tab:m2}
\end{table*}

If collapse is anchored at the first distinguishing branch, then restoring autonomous accessibility during continuation training should hinge specifically on supervising that branch decision rather than on simply adding unlabeled prefixes or downstream tokens.
Table~\ref{tab:s3} and Figure~\ref{fig:s3-mitigation} confirm this prediction directly.

\paragraph{The first distinguishing event drives recovery.}
Under Labeled-Only and +Non-Branch, strategy collapse remains total, with 0\% dual-strategy coverage and zero DFS choices at the first fork.
Crucially, +Prefix-Only also stays at 0\% coverage with 1,540 BFS and zero DFS first forks, even though it retains 92.6\% of +First-Branch's unlabeled supervised tokens on the exact same shared prefixes and masks out only the 7.4\% first distinguishing \texttt{EXPAND} tokens.
Moving just those 7.4\% tokens onto the first fork in +First-Branch restores dual-strategy coverage to 86.0\% and raises Joint Pass@8 to 100.0\%, outperforming token-matched +Full-Trajectory at 65.0\%.
Because +First-Branch, +Prefix-Only, and +Non-Branch match supervised token counts, problem exposure, and full forward-pass sequences, as detailed in Appendix Table~\ref{tab:s3-supervision}, this contrast isolates the single first-fork action as the causal driver of recovery.
A full $2\times 2$ ablation confirms that supervising only the first-fork event (+Fork-Only, without the shared prefix) is itself sufficient, reaching 88.0\% coverage versus 87.5\% for +First-Branch and 0\% for +Prefix-Only and +Non-Branch, consistent with training loss and gradients staying near zero whenever the first fork is masked (Appendix Table~\ref{tab:s3-factorial-s23} and Appendix Figure~\ref{fig:s3-training-dynamics}).
When replayed under equal cumulative token budgets from 16K to 64K tokens per problem, +First-Branch retains a $+79.8$ to $+86.0$ pp coverage advantage over +Prefix-Only and lifts Joint Pass@8 by $+2.25$ pp at 16K and $+2.00$ pp at 64K because the recovered DFS trajectories are shorter and more accurate (Appendix Table~\ref{tab:s3-budget-replay}).

\paragraph{Conditional BFS drops reflect first-fork routing, not execution.}
Restoring autonomous coverage introduces an asymmetric trade-off on tagged prompts.
Compared against Labeled-Only and +Prefix-Only, +First-Branch slightly improves designated DFS by $+1.13$ pp and $+0.63$ pp, respectively, while designated BFS falls by 3.75 pp and 3.38 pp; even so, its designated BFS accuracy remains 5.63 pp higher than +Full-Trajectory, with full paired bounds in Appendix Table~\ref{tab:s3-ni-matrix}.
Both offline replay and online intervention show that this drop comes from occasional misrouting at the first fork rather than weaker BFS execution.
Across 800 BFS-tagged trajectories, +First-Branch routes 31 trajectories to DFS at the first fork versus zero for +Prefix-Only, which accounts for the entire 3.38 pp gap; once both models choose BFS, they incur exactly 90 downstream failures apiece (Appendix Table~\ref{tab:s3-tagged-fork}).
The 194-problem tagged intervention in Figure~\ref{fig:s3-mitigation-b} confirms this causally: under free first-branch choice, +First-Branch trails +Prefix-Only on BFS-tagged prompts by $-2.58$ pp, whereas forcing the same legal BFS first action eliminates the gap completely at 0.00 pp, a result that also replicates on the 112 equal-length problems (Appendix Table~\ref{tab:s3-tagged-fork}).
In short, on seed 17, supervising unlabeled first-branch choices shifts first-fork probability toward DFS with only mild misrouting under BFS tags while leaving downstream BFS execution intact.
Across starting checkpoints, however, this conditional trade-off can be substantially larger: applying +Fork-Only to the DFS-collapsed seed 23 restores unlabeled coverage from 0\% to 86.5\% while preserving tagged BFS ($-1.88$ pp), yet lowers tagged DFS accuracy by 34.88 pp (Appendix Table~\ref{tab:s3-factorial-s23}).

\section{Contrasting Dynamics in Euclidean Geometry}
\label{sec:math-boundary}

In symbolic search, BFS and DFS are evenly paired and similarly reliable, so training without tags keeps both strategies accessible while training with tags causes unlabeled collapse.
We next test whether this pattern holds in natural-language Euclidean geometry, where synthetic and coordinate proofs differ sharply in length and difficulty.

\subsection{Reverse Concentration Under Label Removal}
\label{sec:m2}

\begin{figure}[t]
    \centering
    \includegraphics[width=\columnwidth]{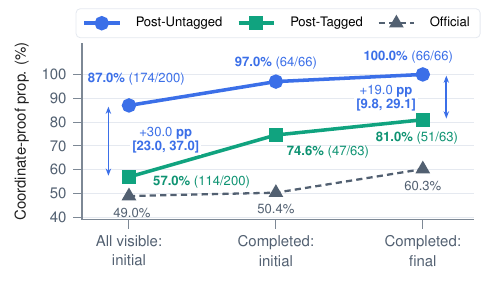}
    \caption{Three-stage coordinate-proof proportion on 200 geometry problems under unlabeled inference (GPT-6.2-sol primary annotation), contrasting Post-Untagged, Post-Tagged, and Official Qwen3-8B.}
    \label{fig:math-concentration}
\end{figure}

Table~\ref{tab:m2} and Figure~\ref{fig:math-concentration} reveal an exact reversal of the symbolic label-removal effect.
Comparing matched official-initialization SFT runs (Post-Tagged vs.\ Post-Untagged), removing training labels does not preserve diversity; instead, it raises unlabeled initial coordinate selection from 57.0\% to 87.0\% and drives completed final coordinate usage to 100.0\%.

Because many geometry trajectories hit the length limit before finishing, looking only at completed answers could confuse which method the model chooses first with which method finishes more often.
Applying Equation~\eqref{eq:math-decomp} separates these effects.
Comparing Post-Untagged against Post-Tagged, neither unequal completion nor mid-proof switching explains the gap; instead, removing training labels shifts the model directly toward coordinate proofs at the start of generation, adding $+30.0$ pp across all 200 responses.
By contrast, the jump from Official to Post-Tagged comes mainly from synthetic proofs truncating more often after SFT rather than from a large shift in initial method choice (Appendix Table~\ref{tab:m2-n0-n3}).

\subsection{Why Label Removal Reverses: Accuracy, Truncation, and Corpus Asymmetry}
\label{sec:m1}

To explain why removing labels has the opposite effect here, we separate the overall impact of geometry SFT from the effect of dropping training labels, with full five-model results in Appendix Table~\ref{tab:m1-full} and Appendix~\ref{app:math-details}.
To keep the tagged versus untagged comparison tightly controlled, our geometry SFT corpus is intentionally narrow rather than a broad general-purpose post-training mix, so fine-tuning official Qwen3-8B lowers overall answer accuracy from 57.0\% for Official to 21.2\% for Post-Tagged.
Crucially, this drop comes mainly from stalling past 24K tokens and exhausting the 64K budget before closing reasoning rather than broken formatting or repetition loops: 74.3\% of Post-Tagged trajectories truncate, almost all with unclosed reasoning blocks, while severe repetition stays at 0.9\%, and among completed responses, answer accuracy remains high at 83.0\% for Post-Tagged and 86.6\% for Post-Untagged (Appendix Table~\ref{tab:rep-audit} and Appendix Figure~\ref{fig:math-think-timeline}).
Models fine-tuned from base weights perform much worse still.

Between Post-Tagged and Post-Untagged, however, overall accuracy and truncation rates are nearly identical.
The $+30.0$ pp rise in coordinate concentration therefore cannot be explained by general SFT degradation or unequal truncation.
Instead, it comes from corpus asymmetry: unlike our balanced, paired symbolic dataset, most geometry training problems have only one verified proof, and longer coordinate proofs account for 65.1\% of all supervised tokens.
Without explicit labels separating the two methods, SFT lets the token-dominant coordinate method take over unlabeled generation while also making the model harder to steer with synthetic-proof tags.

\subsection{Local Continuation and Equal-Budget Scheduling}
\label{sec:m3}

\begin{table}[t]
    \centering
    \footnotesize
    \renewcommand{\arraystretch}{1.15}\setlength{\tabcolsep}{3.5pt}
    \begin{tabularx}{\columnwidth}{@{}Xrrrrr@{}}
        \toprule
        & \multicolumn{2}{c}{\textbf{Unconstrained}} & \multicolumn{2}{c}{\textbf{64K Budget}} & \\
        \cmidrule(lr){2-3} \cmidrule(lr){4-5}
        \textbf{Schedule} & \textbf{Pass} & \textbf{Cov.} & \textbf{Pass} & \textbf{Cov.} & \textbf{Tok.} \\
        \midrule
        Unlabeled       & \textbf{30.5\%} & 0.0\% & \textbf{26.0\%} & 0.0\% & 105K \\
        Geometry-only   & 9.0\%           & 0.0\% & 7.0\%           & 0.0\% & 124K \\
        Coord.-only     & 29.5\%          & 0.0\% & \textbf{26.0\%} & 0.0\% & 107K \\
        \rowcolor{tblwarn}
        Mixed (1G+1C)   & 25.3\%          & \textbf{1.3\%} & 15.5\% & \textbf{0.5\%} & 116K \\
        \bottomrule
    \end{tabularx}
    \caption{Two-sample ($k\!=\!2$) and 64K-budget scheduling on Post-Tagged (200 problems). \textbf{1G+1C} pairs synthetic and coordinate tags; \textbf{Pass}, \textbf{Cov.}, and \textbf{Tok.} give Joint Pass@2, Dual Cov.@2, and mean tokens (Appendix~\ref{app:math-diagnostics}).}
    \label{tab:m3-budget}
\end{table}

Finally, we test whether intervening mid-proof or scheduling both method tags at inference time helps Post-Tagged recover synthetic proofs or improve task accuracy.
To mirror our symbolic first-branch intervention, we identify 11 verified cases where Post-Tagged begins with a synthetic proof before abandoning it for coordinates, truncate each trajectory just before the switch, and nudge the prefix to continue synthetically before letting the model finish (Appendix~\ref{app:math-diagnostics}).
Unlike symbolic search, this mid-proof intervention rarely recovers a complete synthetic proof: most continuations still hit the 64K token limit, and pure synthetic completions remain uncommon.

More revealingly, Table~\ref{tab:m3-budget} shows a clear compute cost when forcing mixed methods across two samples per problem.
Running one synthetic-tagged sample and one coordinate-tagged sample lifts dual-strategy coverage only slightly while sharply reducing Joint Pass@2; under a shared 64K per-problem token budget, pass rate drops from 26.0\% under unlabeled or coordinate-only sampling to 15.5\% under mixed scheduling.
The reason is straightforward. Whereas the suppressed DFS strategy in symbolic search was actually more accurate than BFS, synthetic geometry here is much weaker at 9.0\% Pass@2 and truncates far more often.
Forcing diversity across unequal strategies therefore shifts compute away from the stronger method, showing that higher strategy coverage improves test-time scaling only when the alternative strategies are themselves reliable.

\section{Conclusion}
\label{sec:conclusion}

This work shows that \textbf{autonomous strategy accessibility} and \textbf{execution capability} are distinct dimensions of multi-strategy reasoning.
In symbolic search, tag-trained models execute both BFS and DFS when prompted yet collapse onto one seed-dependent strategy without tags. Single-step interventions trace this gap to the first distinguishing fork, where one legal step unlocks substantial prompt-free execution while tags can still prevent later drift when recovering BFS. Brief continuation SFT on unlabeled first-branch choices restores dual-strategy coverage alongside seed-dependent trade-offs on tagged accuracy.

In Euclidean geometry, where coordinate proofs dominate training length and reliability, removing tags instead intensifies collapse and forcing mixed strategies under equal compute lowers accuracy.
Together, these results show that multi-strategy evaluation must track autonomous coverage, conditional execution, and equal-budget accuracy jointly, and that useful test-time diversity requires both supervising early branching decisions and ensuring that alternative strategies are reliable and complementary.

\section*{Limitations}

Several scope limitations qualify our findings:
\begin{itemize}\setlength{\itemsep}{2pt}\setlength{\parskip}{0pt}
    \item \textbf{Behavioral-level localization.} Our interventions and loss-mask ablations localize strategy collapse and first-fork misrouting at the output-event level; explaining which internal representations or attention circuits produce this branch preference remains open for mechanistic analysis.
    \item \textbf{Practical utility under equal compute.} While +First-Branch lifts equal-budget symbolic Joint Pass@8 at 16K and 64K (32K CI spans zero) and preserves downstream BFS execution on seed 17 when the first action is forced, it still incurs a 3.38--3.75 pp free-routing drop on BFS-tagged prompts, and applying +Fork-Only to the DFS-collapsed seed 23 lowers tagged DFS accuracy by 34.88 pp (whose breakdown between first-fork misrouting and downstream execution remains open). In geometry, mixed scheduling lowers equal-budget Joint Pass@2 (Table~\ref{tab:m3-budget}). Demonstrating equal-cost out-of-distribution task pass gains under genuine natural-language strategy complementarity remains future work.
    \item \textbf{Math corpus asymmetry and local sample size.} The geometry SFT corpus has imbalanced problem pairing (115 dual vs.\ 324 single-solution) and token supervision (65.1\% coordinate), and post-SFT models incur high 64K truncation rates (Appendix Table~\ref{tab:m1-full}). The local-continuation study spans 11 verified mid-proof switch cases (Appendix~\ref{app:math-diagnostics}) and represents a small-sample observation.
\end{itemize}

\bibliography{custom}

\appendix

\section{Symbolic Search Environment Specification and Baseline Protocol}
\label{app:w1-s1}

\paragraph{Task formulation and state transitions.}
Following \citet{prior2026multistrategy}, each symbolic resource-planning problem defines $d$ resource types, an initial nonnegative integer inventory $\mathbf{s}_0 \in \mathbb{Z}_{\ge 0}^d$, a goal threshold $\mathbf{g} \in \mathbb{Z}_{\ge 0}^d$, and an ordered list of conversion rules $\mathcal{R} = \{r_0, r_1, \dots\}$.
Each rule $r$ consumes a resource vector $\mathbf{u}_r$ and produces a different vector $\mathbf{v}_r$ without increasing the total resource count ($\|\mathbf{v}_r\|_1 \le \|\mathbf{u}_r\|_1$).
A rule applies at state $\mathbf{s}$ whenever every required resource is available ($\mathbf{s} \succeq \mathbf{u}_r$), yielding the next state $\mathbf{s}' = \mathbf{s} - \mathbf{u}_r + \mathbf{v}_r$.
Because total resources never grow and no rule leaves a state unchanged, the reachable state space is always finite.
Search finishes as soon as an expanded node satisfies $\mathbf{s} \succeq \mathbf{g}$.
In prompts and trajectories, state vectors list only nonzero resources (for example, \texttt{B:1 D:1 E:1}).

\paragraph{Prompt format and strategy conditioning.}
Each user prompt contains four fields with no system message: the resource list (\texttt{RESOURCES}), initial inventory (\texttt{INITIAL}), goal requirement (\texttt{GOAL}), and numbered conversion rules (\texttt{RULES}).
For strategy-labeled runs (Mixed+label, Tag+BFS, and Tag+DFS), we add a single line at the very top of the prompt (\texttt{STRATEGY BFS} or \texttt{STRATEGY DFS}); unlabeled runs omit this line.
At inference, the assistant turn starts from a prefilled \texttt{<think>\textbackslash n} prefix, writes the search trajectory inside the reasoning block, closes \texttt{</think>}, and outputs \texttt{PLAN} followed by \texttt{END}.

\paragraph{Event grammar, frontier scheduling, and executable verification.}
Table~\ref{tab:search-event-semantics} lists the seven event keywords.
Starting from root node \texttt{n0} with state $\mathbf{s}_0$, each step removes the next waiting node from the frontier with \texttt{EXPAND n STATE} $\mathbf{s}$ and checks whether it meets the goal.
If not, the solver tries every applicable rule in rule-index order: unseen states become new frontier nodes via \texttt{NEW n' VIA r STATE} $\mathbf{s}'$, whereas already visited states point back to their original node via \texttt{DUP n' VIA r}.
Each expansion ends with \texttt{CLOSE n} to commit the frontier update, even when no new states are found.
BFS takes the oldest waiting node from the front of the frontier (queue order), whereas DFS takes the first newly discovered child of the most recently expanded node (stack order, matching standard recursive DFS).
Figures~\ref{fig:symbolic-qa-example} and~\ref{fig:env-graph} show a complete worked example and its state-transition graph: both strategies expand \texttt{n0} and \texttt{n1} identically before diverging at \texttt{EXPAND n2} for BFS versus \texttt{EXPAND n4} for DFS.

A deterministic verifier replays every event from $\mathbf{s}_0$ to check syntax, complete rule listing before each \texttt{CLOSE}, exact \texttt{NEW}/\texttt{DUP} tracking, and strict adherence to BFS or DFS order.
A legal trajectory counts as pure BFS or pure DFS only if it matches exclusively that search order; if no distinguishing fork occurs before reaching a goal, it is marked compatible with both.
Separately, the verifier executes \texttt{PLAN} from $\mathbf{s}_0$ to check that every step is legal and reaches a goal state, accepting any valid plan regardless of length.
\textbf{Joint success} requires both a legal search trajectory and a valid goal-reaching plan.

\begin{table}[t]
    \centering
    \footnotesize
    \renewcommand{\arraystretch}{1.14}\setlength{\tabcolsep}{4pt}
    \begin{tabularx}{\columnwidth}{@{}lX@{}}
        \toprule
        \textbf{Event Syntax} & \textbf{Operational Semantics} \\
        \midrule
        \texttt{EXPAND n STATE} $\mathbf{s}$ & Pop node \texttt{n} from frontier, verify its state vector $\mathbf{s}$, and check goal condition $\mathbf{s} \succeq \mathbf{g}$. \\
        \texttt{NEW n' VIA r STATE} $\mathbf{s}'$ & Apply rule \texttt{r} to current node and register an unseen state $\mathbf{s}'$ as new frontier node \texttt{n'}. \\
        \texttt{DUP n' VIA r} & Rule \texttt{r} yields a previously seen state; reference its first registered node \texttt{n'} without adding a node. \\
        \texttt{CLOSE n} & Finish enumerating all applicable rules in canonical order for node \texttt{n} and commit frontier update. \\
        \texttt{GOAL n} & Mark expanded node \texttt{n} as satisfying $\mathbf{s} \succeq \mathbf{g}$; no \texttt{NEW}, \texttt{DUP}, or \texttt{CLOSE} follows. \\
        \texttt{PLAN r1 ... rk} & Emit executable forward rule sequence from $\mathbf{s}_0$ to a goal state (outside \texttt{</think>}). \\
        \texttt{END} & Terminate trajectory. \\
        \bottomrule
    \end{tabularx}
    \caption{Symbolic search event grammar and verifier semantics (adapted from \citealp{prior2026multistrategy}). Vectors use sparse named counts (\texttt{B:1 D:1 E:1}); unlisted resources have count zero.}
    \label{tab:search-event-semantics}
\end{table}

\begin{figure*}[t]
    \centering
    \scriptsize
    \linespread{1.14}\selectfont
    \renewcommand{\arraystretch}{1.12}\setlength{\tabcolsep}{6pt}
    \begin{tabularx}{\textwidth}{@{}%
        >{\raggedright\arraybackslash}p{0.31\textwidth}%
        >{\raggedright\arraybackslash}p{0.33\textwidth}%
        >{\raggedright\arraybackslash}X@{}}
        \toprule
        \textbf{User Prompt \& Shared Valid Prefix ($h_0$)} & \textbf{BFS Continuation} & \textbf{DFS Continuation} \\
        \midrule
        \begin{minipage}[t]{\linewidth}\ttfamily\linespread{1.14}\selectfont
        \textcolor{black!55}{[STRATEGY BFS | DFS]}~\textrm{\textit{(labeled only)}}\\
        RESOURCES A B C D E F G H\\
        INITIAL B:1 D:1 E:1\\
        GOAL H:1\\
        RULES\\
        r0: A:1 -> G:1\\
        r1: F:1 G:1 -> A:1\\
        r2: A:1 D:1 -> H:1\\
        r3: A:1 -> H:1\\
        r4: A:1 D:1 -> G:1\\
        r5: D:1 -> C:1\\
        r6: A:1 F:1 -> G:1\\
        r7: B:1 -> G:1\\
        r8: G:1 -> A:1\\
        r9: B:1 -> E:1\\[5pt]
        \textrm{\textbf{Shared valid prefix $h_0$ (identical):}}\\[2pt]
        <think>\\
        EXPAND n0 STATE B:1 D:1 E:1\\
        NEW n1 VIA r5 STATE B:1 C:1 E:1\\
        NEW n2 VIA r7 STATE D:1 E:1 G:1\\
        NEW n3 VIA r9 STATE D:1 E:2\\
        CLOSE n0\\
        EXPAND n1 STATE B:1 C:1 E:1\\
        NEW n4 VIA r7 STATE C:1 E:1 G:1\\
        NEW n5 VIA r9 STATE C:1 E:2\\
        CLOSE n1
        \end{minipage}
        &
        \begin{minipage}[t]{\linewidth}\ttfamily\linespread{1.14}\selectfont
        \colorbox{tblhl}{\textbf{EXPAND n2 STATE D:1 E:1 G:1}}\\[1pt]
        DUP n4 VIA r5\\
        NEW n6 VIA r8 STATE A:1 D:1 E:1\\
        CLOSE n2\\
        EXPAND n3 STATE D:1 E:2\\
        DUP n5 VIA r5\\
        CLOSE n3\\
        EXPAND n4 STATE C:1 E:1 G:1\\
        NEW n7 VIA r8 STATE A:1 C:1 E:1\\
        CLOSE n4\\
        EXPAND n5 STATE C:1 E:2\\
        CLOSE n5\\
        EXPAND n6 STATE A:1 D:1 E:1\\
        DUP n2 VIA r0\\
        NEW n8 VIA r2 STATE E:1 H:1\\
        NEW n9 VIA r3 STATE D:1 E:1 H:1\\
        NEW n10 VIA r4 STATE E:1 G:1\\
        DUP n7 VIA r5\\
        CLOSE n6\\
        EXPAND n7 STATE A:1 C:1 E:1\\
        DUP n4 VIA r0\\
        NEW n11 VIA r3 STATE C:1 E:1 H:1\\
        CLOSE n7\\
        EXPAND n8 STATE E:1 H:1\\
        GOAL n8\\
        </think>\\
        PLAN r7 r8 r2\\
        END
        \end{minipage}
        &
        \begin{minipage}[t]{\linewidth}\ttfamily\linespread{1.14}\selectfont
        \colorbox{tblwarn}{\textbf{EXPAND n4 STATE C:1 E:1 G:1}}\\[1pt]
        NEW n6 VIA r8 STATE A:1 C:1 E:1\\
        CLOSE n4\\
        EXPAND n6 STATE A:1 C:1 E:1\\
        DUP n4 VIA r0\\
        NEW n7 VIA r3 STATE C:1 E:1 H:1\\
        CLOSE n6\\
        EXPAND n7 STATE C:1 E:1 H:1\\
        GOAL n7\\
        </think>\\
        PLAN r5 r7 r8 r3\\
        END\\[9pt]
        \rmfamily\textbf{First distinguishing branch:}\\[2pt]
        After \texttt{CLOSE n1}, both strategies share the exact 9-line prefix $h_0$ and identical active frontier nodes $\{\texttt{n2},\texttt{n3},\texttt{n4},\texttt{n5}\}$:
        \begin{itemize}\setlength{\itemsep}{2pt}\setlength{\parskip}{0pt}\setlength{\leftmargin}{10pt}
            \item \textbf{BFS} pops the oldest node \texttt{n2}, yielding a longer trajectory (36 lines) and a shorter 3-step plan (\texttt{r7 r8 r2}).
            \item \textbf{DFS} pops the newest first child \texttt{n4}, reaching a goal faster (20 lines) via a 4-step plan (\texttt{r5 r7 r8 r3}).
        \end{itemize}
        Online intervention (Force-BFS / Force-DFS) prefills only this single highlighted \texttt{EXPAND} action on top of $h_0$; first-branch continuation SFT (+First-Branch) computes training loss on unlabeled tokens through this line.
        \end{minipage} \\
        \bottomrule
    \end{tabularx}
    \caption{Worked paired BFS/DFS example in the symbolic resource-planning environment (instance from \citealp{prior2026multistrategy}). Both strategies emit an identical shared valid prefix $h_0$ before diverging at the highlighted first distinguishing \texttt{EXPAND} action.}
    \label{fig:symbolic-qa-example}
\end{figure*}

\begin{figure*}[t]
    \centering
    \includegraphics[width=\textwidth]{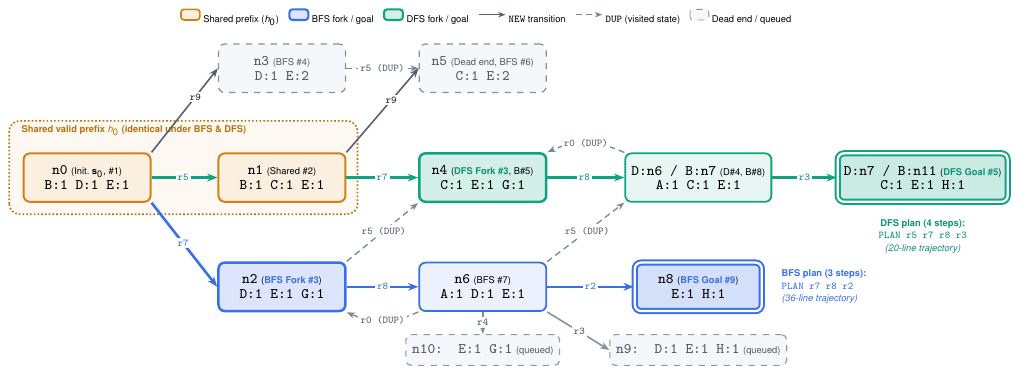}
    \caption{State-transition graph for the symbolic resource-planning instance in Figure~\ref{fig:symbolic-qa-example}. Nodes denote resource inventory states, solid edges denote first-discovery (\texttt{NEW}) rule applications, and dashed edges denote duplicate (\texttt{DUP}) transitions to already registered states. Node IDs after the first branch reflect strategy-specific discovery order (\texttt{B:} BFS, \texttt{D:} DFS), and \texttt{\#} marks expansion order.}
    \label{fig:env-graph}
\end{figure*}

\begin{figure}[t]
    \centering
    \includegraphics[width=\columnwidth]{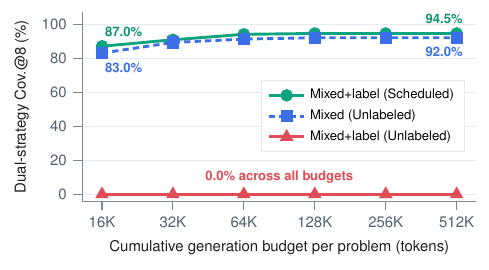}
    \caption{Symbolic dual-strategy Cov.@8 across matched cumulative per-problem generation token budgets (16K--512K). Mixed+label (Unlabeled) remains 0.0\% across all budgets, whereas Scheduled rises from 87.0\% (16K) to 94.5\% (128K--512K) and Mixed (Unlabeled) from 83.0\% to 92.0\%.}
    \label{fig:s1-budget}
\end{figure}

\paragraph{Historical baseline and equal-budget replay.}
Table~\ref{tab:w1-baseline} summarizes the baseline training recipe from \citet{prior2026multistrategy} used for our starting checkpoints: 600 steps of BF16 full-parameter SFT on 10K Easy and 10K Medium paired problems, using Adam with $(\beta_1,\beta_2)=(0.9,0.95)$, peak learning rate $8\times 10^{-5}$ decaying to $8\times 10^{-6}$, and a 65,536-token YaRN-2 context window.
For the same-weight evaluation in Table~\ref{tab:s1}, every request uses a 65,536-token context window with temperature $1$ and top-$p=0.95$.
Figure~\ref{fig:s1-budget} replays all 4,800 generated trajectories under six cumulative token budgets per problem, from 16K up to 512K (where 512K includes all 8 rollouts).
Under external scheduling, we alternate BFS and DFS trajectories and average across starting with BFS versus starting with DFS; unlabeled runs keep their original sampling order.
Whenever the next trajectory would exceed the remaining budget, it uses up the remaining quota and is not counted toward coverage.
Without a budget cap, paired coverage gains over unlabeled Mixed+label are $+94.5$ pp for external scheduling and $+92.0$ pp for Mixed.
Even at a 16K budget, external scheduling already leads by $+87.0$ pp, reaching 90.8\% at 32K and 94.0\% at 64K (compared with 89.2\% and 91.2\% for Mixed).
Under external scheduling, conditional pure-strategy accuracy is 85.0\% for BFS and 91.5\% for DFS.

\begin{table}[t]
    \centering
    \footnotesize
    \renewcommand{\arraystretch}{1.14}\setlength{\tabcolsep}{4pt}
    \begin{tabularx}{\columnwidth}{@{}Xlrr@{}}
        \toprule
        \textbf{Training} & \textbf{Inference} & \textbf{Joint (/1K)} & \textbf{Cov.@8 (/200)} \\
        \midrule
        Mixed       & Unlabeled   & 992/1,000 & 189/200 \\
        Mixed+label & Designated  & 985/1,000 & 189/200 \\
        Mixed+label & Unlabeled   & 979/1,000 & --- \\
        \bottomrule
    \end{tabularx}
    \caption{Historical symbolic baseline (Qwen3-4B-Base, 20K paired problems, $\approx$600M tokens, seed 17) on 1,000 validation problems. Under the shared frozen evaluation protocol of Table~\ref{tab:s1}, Mixed attains 184/200 Cov.@8 and unlabeled Mixed+label attains 0/200.}
    \label{tab:w1-baseline}
\end{table}

\paragraph{Multi-seed and fresh-problem replication.}
To verify that autonomous collapse is neither specific to seed 17 nor tied to the original 200 test problems, we trained two additional independent Mixed+label and Mixed checkpoints (seeds 23 and 41) and evaluated them on 200 newly generated held-out problems (Table~\ref{tab:s1-multiseed}).
We also added a Random-Tag (IID) control that draws BFS or DFS independently at random for each rollout, checking whether coverage gains depend on exact 4+4 quota balancing.
Both independent tag-trained checkpoints exhibit total unlabeled collapse (0/200 dual-strategy coverage) alongside near-ceiling Pass@8 (197/200 and 200/200), while 4+4 scheduling restores 193/200 and 196/200 coverage and Random-Tag (IID) closely tracks it at 191/200 and 192/200 (differing by only $-1.00$ pp on seed 23 and $-2.00$ pp on seed 41).
Crucially, the two seeds collapse in opposite directions on the 1,600 unlabeled rollouts: seed 41 chooses BFS on 1,569 legal first forks and DFS on 0, whereas seed 23 chooses DFS on 1,569 and BFS on 0, confirming that unlabeled collapse reflects symmetry breaking rather than an intrinsic preference for BFS.

\begin{table*}[t]
    \centering
    \small
    \renewcommand{\arraystretch}{1.15}\setlength{\tabcolsep}{4.5pt}
    \begin{tabularx}{\textwidth}{@{}lXrrr@{}}
        \toprule
        \textbf{Seed (Default)} & \textbf{Checkpoint (Inference)} & \textbf{Cov.@8 (/200)} & \textbf{Pass@8 (/200)} & \textbf{Cov.\ Diff.\ vs.\ Unlab.\ (pp, 95\% CI)} \\
        \midrule
        \multirow{4}{*}{Seed 23 (DFS)} & Mixed+label (8 Unlabeled)    & 0 (0.0\%)    & 197 (98.5\%) & Baseline \\
        & \cellcolor{tblhl}Mixed+label (4 BFS + 4 DFS)  & \cellcolor{tblhl}\textbf{193 (96.5\%)} & \cellcolor{tblhl}199 (99.5\%) & \cellcolor{tblhl}$+96.50$ $[94.00, 99.00]$ \\
        & Mixed+label (Random-Tag IID) & 191 (95.5\%) & 199 (99.5\%) & $+95.50$ $[92.50, 98.00]$ \\
        & Mixed (8 Unlabeled)          & 192 (96.0\%) & 199 (99.5\%) & $+96.00$ $[93.00, 98.50]$ \\
        \midrule
        \multirow{4}{*}{Seed 41 (BFS)} & Mixed+label (8 Unlabeled)    & 0 (0.0\%)    & 200 (100.0\%) & Baseline \\
        & \cellcolor{tblhl}Mixed+label (4 BFS + 4 DFS)  & \cellcolor{tblhl}\textbf{196 (98.0\%)} & \cellcolor{tblhl}199 (99.5\%) & \cellcolor{tblhl}$+98.00$ $[96.00, 99.50]$ \\
        & Mixed+label (Random-Tag IID) & 192 (96.0\%) & 200 (100.0\%) & $+96.00$ $[93.00, 98.50]$ \\
        & Mixed (8 Unlabeled)          & 188 (94.0\%) & 200 (100.0\%) & $+94.00$ $[90.50, 97.00]$ \\
        \bottomrule
    \end{tabularx}
    \caption{Multi-seed replication of autonomous collapse vs.\ external scheduling on 200 fresh symbolic problems (8 samples per problem). Random-Tag (IID) draws BFS or DFS independently at each sample slot. Seed 23 defaults exclusively to DFS (0 BFS / 1,569 DFS legal first forks), whereas seed 41 defaults exclusively to BFS (1,569 BFS / 0 DFS).}
    \label{tab:s1-multiseed}
\end{table*}

\section{Theoretical Notes on Unlabeled Routing and Branch Events}
\label{app:theory}

\paragraph{Why label-only SFT does not constrain unlabeled routing.}
When labeled prompts $(x, z)$ and unlabeled prompts $(x, \varnothing)$ occupy disjoint input prefixes, minimizing the tag-conditioned cross-entropy loss $\mathcal{L}_c(\theta) = -\mathbb{E}_{x,z,y\sim p_z}\log p_\theta(y\mid x, z)$ directly constrains each tagged conditional distribution $p_\theta(\cdot\mid x, z)$ but places no direct objective constraint on the unlabeled distribution $q_\theta(\cdot\mid x) = p_\theta(\cdot\mid x, \varnothing)$.
Consequently, a sufficiently expressive model can achieve near-optimal tagged execution under both $z \in \{\text{BFS}, \text{DFS}\}$ while concentrating $q_\theta(\cdot\mid x)$ almost entirely on a single branch at the first fork.

\paragraph{Multi-token branch event probabilities.}
A single \texttt{EXPAND} action can span several tokens. Let $\mathcal{A}_z(h)$ be the set of complete event strings that select strategy $z$ after the valid prefix $h$.
If the strings are mutually exclusive and no complete string is a prefix of another, their probabilities add. Under unlabeled decoding, the entry probability in Equation~\eqref{eq:entry-exec} is
\begin{equation*}
    \rho_z(h) = \sum_{\alpha \in \mathcal{A}_z(h)}
    \prod_{t=1}^{|\alpha|} P_h(\alpha_t \mid \alpha_{<t}).
\end{equation*}
We estimate entry rates by replaying the sampled continuations and counting the first valid distinguishing action. Invalid or undetermined actions remain in the denominator. For the execution test, we prefill one canonical action and use the verifier to score the continuation.

\section{First-Branch Replay, Prefix Audits, and Paired Contrasts}
\label{app:s2-controls}

\paragraph{Prefix checks, paired contrasts, and offline replay.}
Among the 200 held-out symbolic problems, 194 have teacher trajectories with an identical valid prefix followed by two distinct legal first-branch actions; the remaining 6 reach a goal without ever branching.
Checking all 776 continuations per condition confirms that the prefilled BFS and DFS actions append cleanly to the exact same shared prefix, and that adding a prompt tag leaves the assistant prefix unchanged.
In 112 of the 194 problems, the prefilled BFS and DFS actions have the exact same token length, while in the other 82 problems they differ by 3 or 6 tokens.
Table~\ref{tab:s2-length} lists all paired contrasts and one-sided 95\% lower bounds.
Force-DFS remains comfortably above the $-5$ pp tolerance threshold relative to Tag+DFS on both the full 194-problem set (lower bound $-1.55$ pp) and the 112 equal-length subset (lower bound $-2.68$ pp).
Table~\ref{tab:s2-offline} further replays 1,000 historical validation trajectories per condition purely deterministically without any model or judge calls, recording the first step where BFS and DFS choose different nodes; 20 problems have no distinguishing fork and stay in the denominator across all three conditions.

\begin{table*}[t]
    \centering
    \small
    \renewcommand{\arraystretch}{1.15}\setlength{\tabcolsep}{5pt}
    \begin{tabularx}{\textwidth}{@{}Xlrrr@{}}
        \toprule
        \textbf{Paired Contrast (Subset)} & \textbf{Endpoint} & \textbf{Diff.\ (pp)} & \textbf{95\% Bootstrap CI} & \textbf{1-Sided 95\% LB} \\
        \midrule
        Force-DFS $-$ Free (Full, 194)    & Pure DFS joint          & $+95.9$ & $[93.6, 97.8]$  & $+94.1$ \\
        Force-DFS $-$ Free (Full, 194)    & Pure DFS + post choice  & $+92.8$ & $[89.4, 95.7]$  & $+89.9$ \\
        \rowcolor{tblhl}
        Force-DFS $-$ Tag+DFS (Full, 194) & Pure DFS joint          & $-0.52$ & $[-1.5, 0.0]$   & $-1.55$ \\
        \rowcolor{tblhl}
        Force-DFS $-$ Tag+DFS (Full, 194) & Pure DFS + post choice  & $-0.52$ & $[-1.5, 0.0]$   & $-1.55$ \\
        Force-BFS $-$ Tag+BFS (Full, 194) & Pure BFS joint          & $-0.1$  & $[-0.6, 0.3]$   & $-0.5$ \\
        Force-DFS $-$ Free (Eq.-len, 112) & Pure DFS joint          & $+95.5$ & $[92.4, 98.0]$  & --- \\
        Force-DFS $-$ Free (Eq.-len, 112) & Pure DFS + post choice  & $+93.8$ & $[89.7, 97.1]$  & --- \\
        Force-DFS $-$ Tag+DFS (Eq.-len, 112) & Pure DFS joint       & $-0.89$ & $[-2.7, 0.0]$   & $-2.68$ \\
        \bottomrule
    \end{tabularx}
    \caption{Complete first-branch intervention paired contrasts and equal-length prefix sensitivity. On the 112 equal-length problems (448 rollouts/condition), Free scores 0/448, Force-BFS scores 404/448 pure BFS, and Force-DFS scores 428/448 pure DFS (420/448 with subsequent distinguishing choice).}
    \label{tab:s2-length}
\end{table*}

\begin{table}[t]
    \centering
    \footnotesize
    \renewcommand{\arraystretch}{1.14}\setlength{\tabcolsep}{4pt}
    \begin{tabularx}{\columnwidth}{@{}Xrrrr@{}}
        \toprule
        \textbf{Condition (1K traj.)} & \textbf{BFS} & \textbf{DFS} & \textbf{Undet.} & \textbf{Joint} \\
        \midrule
        Unlab.\ train, unlab.\ eval & 463 & 517 & 20 & 992 \\
        Label train, label eval     & 491 & 489 & 20 & 985 \\
        \rowcolor{tblwarn}
        Label train, unlab.\ eval   & \textbf{980} & \textbf{0} & 20 & 979 \\
        \bottomrule
    \end{tabularx}
    \caption{Offline replay of first distinguishing strategy choice across 1,000 historical validation trajectories per condition (zero truncations). \textbf{Undet.} counts trajectories with no determinable distinguishing fork, and \textbf{Joint} counts jointly valid solutions.}
    \label{tab:s2-offline}
\end{table}

\paragraph{Natural-prefix intervention and cross-seed replication.}
We extend our first-branch intervention in two ways (Table~\ref{tab:s2-replication}): first, replacing teacher shared prefixes with naturally reached model prefixes from unlabeled rollouts (193 eligible problems on seed 17 and 196 on seed 23); second, replicating the teacher-prefix intervention on both additional training seeds (198 eligible problems each on seeds 23 and 41).
On seed 17 natural prefixes, prefilling one legal DFS step raises strict pure-DFS pass from 0/772 to 726/772 (94.0\%, with 702/772 making at least one subsequent autonomous DFS choice), closely matching Tag+DFS at 733/772 (one-sided lower bound $-2.33$ pp, well above $-5$ pp).
The BFS-collapsed seed 41 replicates this closely on fresh teacher prefixes, jumping from 0/792 to 745/792 (94.1\%) versus 747/792 for Tag+DFS (lower bound $-0.76$ pp).

On the DFS-collapsed seed 23, prefilling one legal BFS step still produces a large gain on both teacher prefixes (0/792 to 526/792, $+66.41$ pp) and natural prefixes (0/784 to 522/784, $+66.58$ pp).
Unlike DFS recovery, however, untagged Force-BFS trails Tag+BFS by over 21 pp (526 vs.\ 697 on teacher prefixes; 522 vs.\ 694 on natural prefixes, difference $-21.94$ pp).
The trajectory breakdown in Panel~(b) of Table~\ref{tab:s2-replication} pinpoints why: after taking the forced BFS first step, untagged Force-BFS later deviates away from BFS on 190/792 teacher-prefix and 186/784 natural-prefix continuations, whereas Tag+BFS records 0/792 and 0/784 later deviations (and untagged Force-BFS actually incurs slightly fewer search-validation errors than Tag+BFS).
Thus, while a single legal step unlocks substantial execution in both directions, prompt conditioning continues to protect against later drift when recovering BFS from a DFS-collapsed model.

\begin{table*}[t]
    \centering
    \footnotesize
    \renewcommand{\arraystretch}{1.14}\setlength{\tabcolsep}{3.5pt}
    \begin{tabularx}{\textwidth}{@{}Xlrrrrr@{}}
        \toprule
        \multicolumn{7}{@{}l@{}}{\textbf{(a) Single-Step Intervention Across Natural Prefixes and Additional Seeds (Strict Pure-Strategy Joint Pass)}} \\
        \midrule
        \textbf{Seed / Prefix (Probs)} & \textbf{Strategy} & \textbf{Free} & \textbf{Forced} & \textbf{Tag+Forced} & \textbf{Forced $-$ Free (95\% CI)} & \textbf{1-Sided LB} \\
        \midrule
        Seed 17, Natural (193) & BFS (default)    & 684/772 & 684/772 & 688/772 & $+0.00$ $[0.00, 0.00]$   & $-1.17$ \\
        \rowcolor{tblhl}
        Seed 17, Natural (193) & DFS (suppressed) & 0/772   & 726/772 & 733/772 & $+94.04$ $[91.32, 96.37]$ & $-2.33$ \\
        Seed 41, Teacher (198) & BFS (default)    & 708/792 & 709/792 & 703/792 & $+0.13$ $[0.00, 0.38]$   & $+0.25$ \\
        \rowcolor{tblhl}
        Seed 41, Teacher (198) & DFS (suppressed) & 0/792   & 745/792 & 747/792 & $+94.07$ $[91.92, 96.09]$ & $-0.76$ \\
        Seed 23, Teacher (198) & DFS (default)    & 737/792 & 738/792 & 741/792 & $+0.13$ $[0.00, 0.38]$   & $-1.14$ \\
        \rowcolor{tblwarn}
        Seed 23, Teacher (198) & BFS (suppressed) & 0/792   & 526/792 & 697/792 & $+66.41$ $[60.73, 72.10]$ & $-26.14$ \\
        \rowcolor{tblwarn}
        Seed 23, Natural (196) & BFS (suppressed) & 0/784   & 522/784 & 694/784 & $+66.58$ $[60.84, 72.07]$ & $-26.79$ \\
        \midrule
        \multicolumn{7}{@{}l@{}}{\textbf{(b) Failure Breakdown After One Forced BFS Step on DFS-Collapsed Seed 23}} \\
        \midrule
        \textbf{Prefix Source (Probs)} & \textbf{Condition} & \textbf{Total} & \textbf{Strict BFS} & \textbf{Later Dev.} & \textbf{Search / Plan Err.} & \textbf{Trunc.} \\
        \midrule
        Teacher prefix (198) & Force-BFS & 792 & 526 & \textbf{190} & 75 / 0 & 1 \\
        Teacher prefix (198) & Tag+BFS   & 792 & 697 & \textbf{0}   & 93 / 1 & 1 \\
        Natural prefix (196) & Force-BFS & 784 & 522 & \textbf{186} & 72 / 1 & 3 \\
        Natural prefix (196) & Tag+BFS   & 784 & 694 & \textbf{0}   & 89 / 1 & 0 \\
        \bottomrule
    \end{tabularx}
    \caption{Natural-prefix validation and cross-seed first-branch intervention (4 continuations per eligible problem). Under the stricter subsequent-choice criterion (\texttt{+post}), suppressed-strategy Forced vs.\ Tag+Forced counts are 702 vs.\ 709 (seed 17 natural DFS), 697 vs.\ 699 (seed 41 DFS), 498 vs.\ 669 (seed 23 teacher BFS), and 494 vs.\ 666 (seed 23 natural BFS), with identical one-sided lower bounds (pp vs.\ Tag+Forced). In Panel~(b), \textbf{Later Dev.} counts continuations that make a valid non-BFS choice at a subsequent fork before any search or plan error.}
    \label{tab:s2-replication}
\end{table*}

\section{Continuation Training Recipe, Fork-Event Ablation, and Diagnostic Audits}
\label{app:s3-mask}

\begin{figure*}[t]
    \centering
    \includegraphics[width=\textwidth]{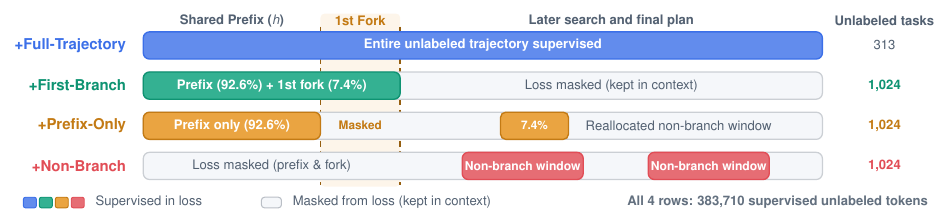}
    \caption{Token-matched continuation-training loss masks on unlabeled symbolic trajectories. Colored spans enter the training loss while gray spans remain in context with loss masked out; all four settings supervise the same 383,710 unlabeled tokens (covering 313 full-trajectory tasks vs.\ 1,024 masked tasks). +First-Branch supervises the shared prefix $h$ (92.6\%) and first fork (7.4\%), +Prefix-Only masks and relocates only the 7.4\% first-fork tokens to a non-branch window, and +Non-Branch excludes both prefix and fork.}
    \label{fig:branch-schematic}
\end{figure*}

\begin{table*}[t]
    \centering
    \small
    \renewcommand{\arraystretch}{1.15}\setlength{\tabcolsep}{4.5pt}
    \begin{tabularx}{\textwidth}{@{}Xrrrrr@{}}
        \toprule
        \textbf{Continuation Regime} & \textbf{Total Seqs} & \textbf{Full Seq.\ Tokens} & \textbf{Unlab.\ Traj.\ (B/D)} & \textbf{Unlab.\ Probs} & \textbf{Unlab.\ Sup.\ Tokens (B / D)} \\
        \midrule
        Labeled-Only  & 2,048 & 4,963,861 & 0 / 0         & 0     & 0 / 0 \\
        +Full-Trajectory   & 2,417 & 5,435,186 & 154 / 215     & 313   & 192,211 / 191,499 \\
        \rowcolor{tblhl}
        +First-Branch & 4,096 & 9,919,530 & 1,024 / 1,024 & 1,024 & 192,211 / 191,499 \\
        \rowcolor{tblhl}
        +Prefix-Only  & 4,096 & 9,919,530 & 1,024 / 1,024 & 1,024 & 192,211 / 191,499 \\
        \rowcolor{tblhl}
        +Non-Branch   & 4,096 & 9,919,530 & 1,024 / 1,024 & 1,024 & 192,211 / 191,499 \\
        \bottomrule
    \end{tabularx}
    \caption{32-step continuation supervision matching across all five regimes. All regimes share the exact same 2,048 labeled sequences (3,150,570 BFS + 1,299,373 DFS supervised tokens). +First-Branch, +Prefix-Only, and +Non-Branch match unlabeled supervised tokens (383,710), problem exposure (1,024 paired problems), and full forward-pass sequence tokens (9,919,530) identically; +Prefix-Only retains 355,168 shared-prefix tokens (177,584 B / 177,584 D) and reallocates the 28,542 masked first-fork tokens (14,627 B / 13,915 D) to non-branch windows on the same trajectory.}
    \label{tab:s3-supervision}
\end{table*}

\paragraph{Training setup, data matching, and +Prefix-Only mask check.}
Out of 20,000 symbolic training problems, 19,624 contain a distinguishing first fork, and 18,738 allow exact per-strategy token matching between +First-Branch and +Non-Branch.
Because only 59 problems contain a single contiguous non-branch span long enough on both strategies, +Non-Branch combines multiple non-branch spans on the same trajectory while strictly excluding every step where BFS and DFS differ.
From the eligible pool, we sample 1,024 training problems (verified disjoint from all validation and test sets) and run all five continuation regimes independently from the same Mixed+label checkpoint via Slime/Megatron full-parameter SFT.
Each run trains for 32 steps on 4 nodes (seed 17, max length 65,536, peak learning rate $8\times 10^{-6}$ decaying via cosine schedule to $8\times 10^{-7}$ after 1 warmup step), with tokenization and loss masks verified across all 128 batches.

To separate the effect of the single first-fork \texttt{EXPAND} action from the shared prefix before it, +Prefix-Only uses the exact same seed, 1,024 problems, sequences, and 32-step batches as +First-Branch (9,919,530 forward-pass tokens in total).
On each unlabeled trajectory, +Prefix-Only keeps 100\% of the shared-prefix loss tokens (355,168 tokens, or 92.6\% of unlabeled supervision), masks out only the first distinguishing \texttt{EXPAND} action (28,542 tokens, or 7.4\%), and moves those exact 28,542 tokens onto legal non-branch spans from the same trajectory (Figure~\ref{fig:branch-schematic} and Table~\ref{tab:s3-supervision}).

Optimization remains stable under Labeled-Only: 1,379 of 1,600 unlabeled rollouts match Init.\ token-for-token and 1,557 match joint pass outcomes.
Tagged dual-strategy coverage (Cov.@8) also stays high across regimes, at 185/200 for Labeled-Only, 184/200 for +Full-Trajectory, 187/200 for +First-Branch, and 185/200 for +Non-Branch.
Across the 1,600 unlabeled rollouts, pure BFS versus pure DFS joint-pass counts are 1,347 vs.\ 0 for Init., 1,354 vs.\ 0 for Labeled-Only, 949 vs.\ 431 for +Full-Trajectory, 632 vs.\ 769 for +First-Branch, and 1,356 vs.\ 0 for +Non-Branch, with at most one truncation in any condition.

\paragraph{Full 2$\times$2 prefix/fork ablation and cross-seed continuation.}
Table~\ref{tab:s3-factorial-s23} reports two further continuation checks under the same 32-step token-matched protocol.
First, Panel~(a) completes the $2\times 2$ factorial over shared-prefix supervision and first-fork supervision on seed 17 (evaluated in a single fresh batch across all five regimes, sharing identical full sequences and per-step unlabeled supervised tokens).
Supervising only the first distinguishing fork event (+Fork-Only, with the remaining unlabeled token budget placed on non-branch spans rather than on the shared prefix) restores coverage to 176/200 (88.0\%, $+88.00$ pp over +Non-Branch), matching +First-Branch at 175/200 ($-0.50$ pp difference and $-0.50$ pp prefix$\times$fork interaction, both spanning zero), whereas +Prefix-Only and +Non-Branch remain at 0/200.
Thus, supervising the first-fork event alone is sufficient to recover coverage without supervising the shared prefix.

\begin{figure*}[t]
    \centering
    \includegraphics[width=\textwidth]{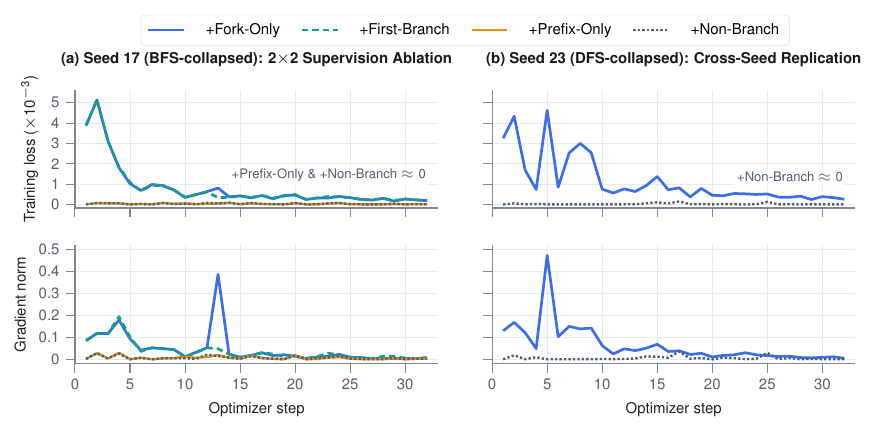}
    \caption{32-step continuation SFT training loss (top) and gradient norm (bottom) under a matched cosine learning-rate schedule ($8\times 10^{-6}\to 6.5\times 10^{-7}$) for the seed 17 2$\times$2 supervision ablation (a) and the DFS-collapsed seed 23 replication (b). Regimes that exclude the first distinguishing fork (+Non-Branch and +Prefix-Only) stay near zero loss and gradient norm throughout training, whereas +Fork-Only and +First-Branch receive the sole non-trivial optimization signal.}
    \label{fig:s3-training-dynamics}
\end{figure*}

Second, Panel~(b) tests whether +Fork-Only generalizes to the opposite collapse direction by starting from the DFS-collapsed seed 23 Mixed+label checkpoint (32 continuation steps with continuation seed 17 on 1,024 problems, 12,600,824 full sequence tokens, and matched unlabeled supervision of 198,565 BFS and 198,132 DFS tokens).
+Fork-Only again restores unlabeled coverage from 0/200 (+Non-Branch) to 173/200 (86.5\%, $+86.50$ pp) and lifts Pass@8 to 200/200, shifting unlabeled first-fork BFS selections from 0 to 544/1,600.
However, while tagged BFS stays close to +Non-Branch (667/800 vs.\ 682/800, $-1.88$ pp, one-sided lower bound $-3.25$ pp), tagged accuracy on the previously collapsed default mode (DFS) drops sharply from 732/800 to 453/800 ($-34.88$ pp, lower bound $-38.25$ pp).
Recovering coverage via first-fork supervision therefore transfers across opposite collapse directions, but can carry a much larger conditional trade-off depending on the starting checkpoint.
Figure~\ref{fig:s3-training-dynamics} confirms this localization during optimization: on both starting checkpoints, +Non-Branch and +Prefix-Only stay near zero training loss and gradient norm throughout all 32 steps, whereas supervising the first fork (+Fork-Only and +First-Branch) supplies the only substantial optimization signal.

\begin{table*}[t]
    \centering
    \footnotesize
    \renewcommand{\arraystretch}{1.14}\setlength{\tabcolsep}{4pt}
    \begin{tabularx}{\textwidth}{@{}Xrrrrr@{}}
        \toprule
        \multicolumn{6}{@{}l@{}}{\textbf{(a) Full 2$\times$2 Shared-Prefix $\times$ First-Fork Factorial on Seed 17 (Matched Fresh Evaluation Batch)}} \\
        \midrule
        \textbf{Continuation Regime} & \textbf{Unlab.\ Cov.@8} & \textbf{Unlab.\ Pass@8} & \textbf{Cov.\ Diff.\ vs.\ +Non-Branch} & \textbf{Tagged BFS (/800)} & \textbf{Tagged DFS (/800)} \\
        \midrule
        Labeled-Only                       & 0 (0.0\%)            & 197 (98.5\%)  & $+0.00$ $[0.00, 0.00]$   & 680 (85.0\%) & 731 (91.4\%) \\
        +Non-Branch (neither)              & 0 (0.0\%)            & 197 (98.5\%)  & Baseline                 & 677 (84.6\%) & 734 (91.8\%) \\
        +Prefix-Only (prefix only)         & 0 (0.0\%)            & 197 (98.5\%)  & $+0.00$ $[0.00, 0.00]$   & 678 (84.8\%) & 732 (91.5\%) \\
        \rowcolor{tblhl}
        +Fork-Only (1st fork only)         & \textbf{176 (88.0\%)} & 200 (100.0\%) & $+88.00$ $[83.50, 92.50]$ & 652 (81.5\%) & 732 (91.5\%) \\
        \rowcolor{tblhl}
        +First-Branch (prefix + 1st fork)  & \textbf{175 (87.5\%)} & 200 (100.0\%) & $+87.50$ $[83.00, 92.00]$ & 653 (81.6\%) & 730 (91.3\%) \\
        \midrule
        \multicolumn{6}{@{}l@{}}{\textbf{(b) Cross-Seed Continuation Starting From DFS-Collapsed Seed 23 (Continuation Seed 17, 32 Steps)}} \\
        \midrule
        \textbf{Continuation Regime} & \textbf{Unlab.\ Cov.@8} & \textbf{Unlab.\ Pass@8} & \textbf{1st Fork (B / D)} & \textbf{Tagged BFS (/800)} & \textbf{Tagged DFS (/800)} \\
        \midrule
        +Non-Branch (Seed 23 init.)        & 0 (0.0\%)            & 198 (99.0\%)  & 0 / 1,536 & 682 (85.3\%) & 732 (91.5\%) \\
        \rowcolor{tblwarn}
        +Fork-Only (Seed 23 init.)         & \textbf{173 (86.5\%)} & 200 (100.0\%) & 544 / 993 & 667 (83.4\%) & \textbf{453 (56.6\%)} \\
        \bottomrule
    \end{tabularx}
    \caption{Complete 2$\times$2 prefix/fork supervision factorial on seed 17 (Panel~a) and cross-seed +Fork-Only replication starting from DFS-collapsed seed 23 (Panel~b). In Panel~(a), +First-Branch $-$ +Fork-Only is $-0.50$ pp $[-2.50, 1.00]$ (prefix$\times$fork interaction $-0.50$ pp $[-2.50, 1.00]$); counts reflect a fresh joint evaluation batch alongside +Fork-Only (hence 175/200 vs.\ 172/200 in Table~\ref{tab:s3}). In Panel~(b), +Fork-Only $-$ +Non-Branch yields $+86.50$ pp $[81.50, 91.00]$ unlabeled coverage, $-1.88$ pp $[-3.50, -0.38]$ tagged BFS (1-sided LB $-3.25$ pp), and $-34.88$ pp $[-38.88, -31.00]$ tagged DFS (1-sided LB $-38.25$ pp; 1 truncation vs.\ 0).}
    \label{tab:s3-factorial-s23}
\end{table*}

\paragraph{First-fork arrival and equal-budget replay.}
Replaying all 1,600 unlabeled rollouts generated from the original 200 test prompts shows that every checkpoint reaches the first legal fork at nearly the same rate: 96.4\% (1,542) for Init., 96.1\% (1,537) for Labeled-Only, 96.3\% (1,540) for +Non-Branch, 96.3\% (1,541) for +Prefix-Only, and 96.4\% (1,542) for +First-Branch, with exactly one illegal action at the fork in each model (exact BFS/DFS counts appear in Table~\ref{tab:s3}).
On Init., the 58 trajectories that never reach a fork consist of 48 legal solutions that finish before any fork and 10 earlier errors.
Whereas Labeled-Only, +Non-Branch, and +Prefix-Only stay locked onto BFS (0 DFS first forks), +First-Branch raises first-fork DFS selection by $+51.06$ pp to 817/1,600 without changing arrival rate ($+0.06$ pp vs.\ +Prefix-Only).
Table~\ref{tab:s3-budget-replay} replays all unlabeled trajectories of +First-Branch and +Prefix-Only under matched cumulative budgets of 16K, 32K, and 64K tokens per problem, averaged over two fixed rollout orders.
Because restored DFS solutions are shorter and more accurate, +First-Branch keeps a $+79.75$ to $+86.00$ pp coverage gain across all three budgets while also improving Joint Pass@8 by $+2.25$ pp at 16K, $+1.50$ pp at 32K, and $+2.00$ pp at 64K (full 95\% CIs in Table~\ref{tab:s3-budget-replay}).

\begin{table*}[t]
    \centering
    \small
    \renewcommand{\arraystretch}{1.15}\setlength{\tabcolsep}{4pt}
    \begin{tabularx}{\textwidth}{@{}Xrrrrrr@{}}
        \toprule
        & \multicolumn{3}{c}{\textbf{Dual-Strategy Coverage (\%)}} & \multicolumn{3}{c}{\textbf{Joint Pass@8 (\%)}} \\
        \cmidrule(lr){2-4} \cmidrule(lr){5-7}
        \textbf{Budget / Prob.} & \textbf{+Prefix-Only} & \textbf{+First-Branch} & \textbf{Diff.\ (pp, 95\% CI)} & \textbf{+Prefix-Only} & \textbf{+First-Branch} & \textbf{Diff.\ (pp, 95\% CI)} \\
        \midrule
        16K & 0.00\% & 79.75\% & $+79.75$ $[74.00, 85.00]$ & 94.50\% & 96.75\% & $+2.25$ $[0.50, 4.25]$ \\
        32K & 0.00\% & 83.75\% & $+83.75$ $[78.50, 88.50]$ & 97.50\% & 99.00\% & $+1.50$ $[-0.75, 4.00]$ \\
        \rowcolor{tblhl}
        64K & 0.00\% & 86.00\% & $+86.00$ $[81.00, 90.50]$ & 98.00\% & 100.00\% & $+2.00$ $[0.50, 4.00]$ \\
        \bottomrule
    \end{tabularx}
    \caption{Equal-budget unlabeled replay comparing +First-Branch against +Prefix-Only on the 200 frozen symbolic problems (averaged over two fixed rollout orders, up to 8 samples/problem; trajectories exceeding remaining budget exhaust the remaining quota and are excluded).}
    \label{tab:s3-budget-replay}
\end{table*}

\begin{table*}[t]
    \centering
    \small
    \renewcommand{\arraystretch}{1.15}\setlength{\tabcolsep}{4.5pt}
    \begin{tabularx}{\textwidth}{@{}Xrrr@{}}
        \toprule
        \textbf{Paired Comparison} & \textbf{Unlab.\ Cov.@8 Diff.\ (pp)} & \textbf{Tagged BFS 1-Sided LB} & \textbf{Tagged DFS 1-Sided LB} \\
        \midrule
        +First-Branch $-$ Init.        & $+86.0$ $[81.0, 90.5]$   & $-5.8$ (fails)  & $-0.4$ (passes) \\
        \rowcolor{tblhl}
        +First-Branch $-$ Labeled-Only & $+86.0$ $[81.0, 90.5]$   & $-5.63$ (fails) & $+0.00$ (passes) \\
        +First-Branch $-$ +Full-Trajectory  & $+21.0$ $[14.5, 28.0]$   & $+3.4$ (passes) & $+0.1$ (passes) \\
        \rowcolor{tblhl}
        +First-Branch $-$ +Prefix-Only & $+86.00$ $[81.00, 90.50]$ & $-5.38$ (fails) & $-0.13$ (passes) \\
        +First-Branch $-$ +Non-Branch  & $+86.0$ $[81.0, 90.5]$   & $-5.5$ (fails)  & $-0.1$ (passes) \\
        +Prefix-Only $-$ +Non-Branch   & $+0.00$ $[0.00, 0.00]$   & $-0.63$ (passes) & $+0.00$ (passes) \\
        +Prefix-Only $-$ Labeled-Only  & $+0.00$ $[0.00, 0.00]$   & $-1.00$ (passes) & $+0.00$ (passes) \\
        \bottomrule
    \end{tabularx}
    \caption{Complete paired coverage differences and conditional execution one-sided 95\% lower bounds against a prespecified $-5$ pp tolerance threshold. Point differences for +First-Branch $-$ +Prefix-Only are $-3.38$ pp (BFS) and $+0.63$ pp (DFS); for +Prefix-Only $-$ Labeled-Only, $-0.38$ pp (BFS) and $+0.50$ pp (DFS); for +Prefix-Only $-$ +Non-Branch, $-0.13$ pp (BFS) and $+0.00$ pp (DFS); for +First-Branch $-$ +Non-Branch, $-3.50$ pp (BFS) and $+0.63$ pp (DFS).}
    \label{tab:s3-ni-matrix}
\end{table*}

\begin{table*}[t]
    \centering
    \small
    \renewcommand{\arraystretch}{1.15}\setlength{\tabcolsep}{4pt}
    \begin{tabularx}{\textwidth}{@{}Xrrrrr@{}}
        \toprule
        \textbf{Tag / Intervention Condition} & \textbf{+Prefix-Only} & \textbf{+First-Branch} & \textbf{Diff.\ (pp, 95\% CI)} & \textbf{1-Sided LB} & \textbf{Interaction (pp)} \\
        \midrule
        \multicolumn{6}{@{}l@{}}{\textit{Post-hoc stage diagnosis on 800 BFS-tagged trajectories}} \\
        \quad Reached legal fork / chose BFS / chose DFS & 768 / 767 / 0 & 772 / 740 / 31 & $-3.38$ $[-5.50, -1.38]$ & --- & --- \\
        \quad Failed after BFS / strict BFS joint pass & 90 / 677 & 90 / 650 & $-3.38$ & $-5.38$ (fails) & --- \\
        \midrule
        \multicolumn{6}{@{}l@{}}{\textit{Online tagged first-branch intervention (194 problems $\times$ 4 = 776 continuations; 448 for eq.-len)}} \\
        \quad BFS tag, Free routing & 706/776 & 686/776 & $-2.58$ $[-4.25, -1.03]$ & --- & --- \\
        \rowcolor{tblhl}
        \quad BFS tag, Forced 1st BFS & 707/776 & 707/776 & \textbf{$+0.00$} $[-1.03, 1.16]$ & \textbf{$-0.90$} (passes) & \textbf{$+2.58$} $[1.42, 3.87]$ \\
        \quad BFS tag, Forced 1st (112 eq.-len) & 402/448 & 403/448 & $+0.22$ $[-1.34, 2.01]$ & $-1.12$ (passes) & --- \\
        \quad DFS tag, Free routing & 744/776 & 748/776 & $+0.52$ $[-0.26, 1.80]$ & --- & --- \\
        \quad DFS tag, Forced 1st DFS & 745/776 & 749/776 & $+0.52$ $[-0.26, 1.80]$ & $-0.13$ (passes) & $+0.00$ $[0.00, 0.00]$ \\
        \bottomrule
    \end{tabularx}
    \caption{Diagnostic decomposition and online tagged first-branch intervention comparing +First-Branch against +Prefix-Only. Differences and confidence bounds under the stricter subsequent-distinguishing-choice criterion (\texttt{+post}) are identical to strict joint pass across all four online rows.}
    \label{tab:s3-tagged-fork}
\end{table*}

\paragraph{Conditional bounds and diagnosis of the tagged BFS drop.}
Table~\ref{tab:s3-ni-matrix} reports all paired coverage differences and one-sided 95\% lower bounds on tagged accuracy.
While +Prefix-Only stays above the $-5$ pp threshold on both BFS and DFS relative to Labeled-Only and +Non-Branch, +First-Branch dips slightly below $-5$ pp on free-routing tagged BFS.
To understand why +First-Branch trails +Prefix-Only by 3.38 pp under BFS tags (650/800 vs.\ 677/800), we combine offline replay of those 800 trajectories with an online tagged intervention on the 194 eligible problems (Table~\ref{tab:s3-tagged-fork}).
In offline replay, +First-Branch reaches a legal first fork on 772 trajectories versus 768 for +Prefix-Only, chooses BFS on 740 versus 767 (a $-3.38$ pp difference), and chooses DFS by mistake on 31 trajectories versus zero.
In a paired slot-by-slot check, 36 trajectories switch from pass under +Prefix-Only to fail under +First-Branch (28 of which pick DFS at the first fork), while 9 switch from fail to pass; once both models pick BFS, they make exactly 90 downstream errors apiece.
Under DFS tags, neither model ever chooses BFS at the first fork (734/800 vs.\ 729/800).

In the online tagged intervention (776 continuations per condition across the 194 problems), both checkpoints start from identical shared prefixes and strategy tags, either choosing freely at the first fork or receiving the same prefilled legal \texttt{EXPAND} action (with its length deducted from the continuation budget).
Under BFS tags, free choice gives 775/776 legal BFS first steps for +Prefix-Only versus 753/776 for +First-Branch, producing a $-2.58$ pp gap in strict joint pass (686/776 vs.\ 706/776).
Forcing the same legal BFS first step removes the gap completely: both models score 707/776 ($+0.00$ pp, one-sided lower bound $-0.90$ pp, with a $+2.58$ pp interaction between free and forced routing; full 95\% CIs in Table~\ref{tab:s3-tagged-fork}).
The same holds when requiring at least one later autonomous branching choice (\texttt{+post}) and on the 112 equal-length problems (403/448 vs.\ 402/448, $+0.22$ pp, lower bound $-1.12$ pp).

\section{Euclidean Geometry Protocol, Provenance, and Ablations}
\label{app:math-details}

\begin{figure*}[t]
\centering
\setlength{\fboxsep}{7pt}
\fcolorbox{black!25}{black!2}{%
\begin{minipage}{\dimexpr\textwidth-2\fboxsep-2\fboxrule\relax}
\footnotesize
\textbf{Euclidean Geometry Prompt Format and Dual-Method Contrast}\\[5pt]
\begin{minipage}[t]{0.50\linewidth}
\textbf{Prompt template (tagged vs.\ unlabeled):}\\[2pt]
\texttt{\scriptsize [User]} \textit{Euclidean plane geometry problem admitting both a synthetic proof and a coordinate proof.}\\
\texttt{\scriptsize Strategy: Synthetic Euclidean geometry}\\
\textit{or} \texttt{\scriptsize Strategy: Cartesian coordinate geometry} \textit{(omitted when unlabeled)}\\[3pt]
\texttt{\scriptsize [Assistant prefill]} \texttt{\scriptsize <think>\textbackslash n}\ \textit{\dots\ derivation \dots}\ \texttt{\scriptsize </think>}\ \textit{final answer}
\end{minipage}%
\hfill
\begin{minipage}[t]{0.47\linewidth}
\textbf{Method contrast:}\\[2pt]
\textbf{Synthetic proof:} draws auxiliary lines or circles, tracks angles, and applies similarity, congruence, or area ratios without coordinate axes.\\[3pt]
\textbf{Coordinate proof:} places vertices on Cartesian axes and solves algebraically (65.1\% of SFT tokens, higher reliability, and the common target of mid-proof \emph{geo$\to$coord} fallbacks).
\end{minipage}
\end{minipage}}
\end{figure*}

\paragraph{Training corpus and synthetic benchmark construction.}
Our geometry SFT corpus is distilled from the MATH training split \citep{hendrycks2021measuring}.
DeepSeek-V4.1-Flash-1017 selects Euclidean geometry problems, Qwen3.8-27B generates full \texttt{<think>} derivations and final solutions for each requested method, and GPT-6.2-sol removes any leakage of the teacher prompt.
After verification, the corpus contains 6,585 trajectories across 439 unique problems: 3,292 synthetic proofs (7.05M supervised tokens) and 3,293 coordinate proofs (13.15M supervised tokens, or 65.1\% of all supervised tokens).
Only 115 problems (26.2\%) retain both verified methods, with 862 synthetic versus 863 coordinate trajectories and nearly matched token lengths (2.07M vs.\ 2.40M tokens, ratio 1.16, per-problem median ratio 1.14).
The remaining 324 problems each provide trajectories from only one method (2,430 synthetic vs.\ 2,430 coordinate trajectories from disjoint problems, totals 4.98M vs.\ 10.75M tokens, ratio 2.16), which accounts for 94.6\% of the total token imbalance.
Tagged SFT appends \texttt{Strategy: Synthetic Euclidean geometry} or \texttt{Strategy: Cartesian coordinate geometry} at the end of each user prompt; untagged SFT drops only that line while keeping identical assistant targets and training schedules.
All four geometry SFT runs use Slime/Megatron full-parameter training on 8$\times$H20 GPUs for 3 epochs (190 steps, global batch size 104, 6 warmup steps, peak learning rate $5\times 10^{-5}$ decaying to $10^{-6}$).

To avoid train--test overlap, GPT-6.2-Astra synthesizes 200 new evaluation problems from scratch (100 normal and 100 hard) such that every problem admits both a synthetic proof and a coordinate proof.
We then calibrate difficulty using eight unlabeled rollouts per problem from Qwen3.8-27B, dividing the 200 problems into 126 normal problems (8/8 solved) and 74 hard problems ($<$8/8 solved) for stratified reporting and bootstrap resampling.
The prompt box at the top of this page summarizes the input format and the contrast between the two proof methods.

\paragraph{Model initialization, loss masking, and decoding.}
All five geometry models and the auxiliary mixed-data run use YaRN-4 context scaling (extending the 32,768-token window to 131,072 tokens, with both training and generation capped at 65,536 tokens).
We verified that our YaRN-4 starting checkpoints point directly to the unmodified weight files of the official post-trained and Base Qwen3-8B models, and initialized optimizer states and random seeds independently for each 190-step run (final losses: 0.3591 for Post-Tagged, 0.3566 for Post-Untagged, and 0.3926 for Base-Untagged).
Across all 6,585 training trajectories, loss is masked out on user prompts and strategy tags and applied only to the assistant's reasoning, closing \texttt{</think>} tag, and final answer; the longest training sequence is 58,142 tokens (tagged) and 58,136 tokens (untagged), well below the 65,536-token cap.
All models are evaluated with SGLang using identical prompts, per-problem seeds, and decoding settings (temperature 0.6, top-$p$ 0.95, no top-$k$ cutoff, and a prefilled \texttt{<think>\textbackslash n} start).

\begin{table*}[t]
    \centering
    \footnotesize
    \renewcommand{\arraystretch}{1.14}\setlength{\tabcolsep}{4pt}
    \begin{tabularx}{\textwidth}{@{}Xrrrr@{}}
        \toprule
        \textbf{Prompt Input / Review Convention} & \textbf{Init.\ Coord.\ (\%)} & \textbf{Comp.\ Select.\ (pp)} & \textbf{Net Shift (pp)} & \textbf{Final Coord.\ (\%)} \\
        \midrule
        \multicolumn{5}{@{}l@{}}{\textit{Three-input trajectory decomposition (Official $\to$ Post-Tagged, Sol primary)}} \\
        \quad Synthetic-geometry tag & 34.5 $\to$ 22.5 & $-1.44 \to -0.28$ & $+26.45 \to -14.81$ & 59.5 $\to$ 7.4 \\
        \quad Coordinate-method tag  & 79.0 $\to$ 87.5 & $+3.79 \to +6.15$ & $-4.10 \to +4.76$   & 78.7 $\to$ 98.4 \\
        \quad Unlabeled              & 49.0 $\to$ 57.0 & $+1.41 \to +17.60$ & $+9.92 \to +6.35$  & 60.3 $\to$ 81.0 \\
        \midrule
        \multicolumn{5}{@{}l@{}}{\textit{Unlabeled Post-Tagged $-$ Official review sensitivity (pp, 95\% CI)}} \\
        \quad Sol primary only                    & $+8.0$ $[0.5, 15.5]$  & $+16.2$ $[6.2, 26.7]$ & $-3.6$ $[-17.1, 10.2]$ & --- \\
        \quad Astra priority on random stratum    & $+7.5$ $[0.0, 15.0]$  & $+15.9$ $[5.8, 26.3]$ & $-3.6$ $[-17.1, 9.9]$  & --- \\
        \quad Astra priority on all valid reviews & $+7.0$ $[-0.5, 14.5]$ & $+17.2$ $[7.0, 27.5]$ & $-0.3$ $[-13.5, 13.2]$ & --- \\
        \bottomrule
    \end{tabularx}
    \caption{Three-input routing decomposition (Official$\to$Post-Tagged) and review-convention sensitivity on unlabeled inference using GPT-6.2-sol (Sol) and GPT-6.2-Astra (Astra). Stronger completion selection holds across all three conventions.}
    \label{tab:m2-n0-n3}
\end{table*}

\begin{table*}[t]
    \centering
    \small
    \renewcommand{\arraystretch}{1.15}\setlength{\tabcolsep}{5pt}
    \begin{tabularx}{\textwidth}{@{}lXrrrrr@{}}
        \toprule
        \textbf{Model} & \textbf{Initialization / SFT Protocol} & \textbf{Ret./Plan} & \textbf{Complete} & \textbf{Trunc.} & \textbf{Ans.\ Correct} & \textbf{Ans.+Deriv.\ Joint} \\
        \midrule
        Official      & Official Qwen3-8B (no SFT) & 600/600 & 364 & 233 & 342 (57.0\%) & 193 (32.2\%) \\
        Post-Tagged   & Official + tagged math SFT          & 600/600 & 153 & 446 & 127 (21.2\%) & 102 (17.0\%) \\
        \rowcolor{tblhl}
        Post-Untagged & Official + untagged math SFT        & 600/600 & 164 & 436 & 142 (23.7\%) & 106 (17.7\%) \\
        Base-Tagged   & Base + tagged math SFT              & 600/600 & 204 & 353 & 17 (2.8\%)   & 10 (1.7\%) \\
        Base-Untagged & Base + untagged math SFT            & 600/600 & 182 & 373 & 20 (3.3\%)   & 13 (2.2\%) \\
        \bottomrule
    \end{tabularx}
    \caption{Five-model geometry evaluation across 200 problems $\times$ 3 prompt conditions (600 returned/planned slots per model, \textbf{Ret./Plan}; 65,536-token cap; Base-Tagged merges 317 retained original generations with 283 recovered slots under identical checkpoint, prompts, decoding parameters, and seeds). Official has 3 format anomalies and Post-Tagged has 1. Training corpus (439 MATH problems): 115 dual-solution (862 Geo / 863 Coord trajectories; 2.07M / 2.40M supervised tokens, ratio 1.16) + 324 single-solution (2,430 / 2,430 trajectories; 4.98M / 10.75M supervised tokens, ratio 2.16); coordinate-proof token proportion $= 65.1\%$ (94.6\% of gap from single-solution problems).}
    \label{tab:m1-full}
\end{table*}

\paragraph{Paired label ablation, difficulty breakdown, and truncated-tail check.}
Table~\ref{tab:m1-full} summarizes full 600-response outcomes across all five geometry models.
Across all three prompt types and both initializations, removing training labels produces no reliable change in completion rate, answer accuracy, or joint accuracy: every 95\% confidence interval spans zero (for example, under official initialization on unlabeled prompts, answer accuracy changes by $+4.0$ pp and joint accuracy by $+1.5$ pp), while strict synthetic-tag adherence dips slightly by $-2.0$ pp.
Breaking down the Official-to-Post-Tagged drop by calibrated difficulty shows large accuracy losses on both easy and hard problems: on unlabeled prompts, accuracy falls by $-32.5$ pp on the 126 normal problems and $-27.0$ pp on the 74 hard problems, and by $-41.5$ pp versus $-26.1$ pp across all three prompts (the original 100/100 synthesis split shows the same pattern, at $-37.0$ pp vs.\ $-24.0$ pp, with no significant gap between difficulty groups).
Finally, 5 truncated Official responses and 9 truncated Post-Tagged responses contain partial text after \texttt{</think>} and were excluded from grading; even treating all of those edge cases as all-correct or all-wrong keeps the overall accuracy difference strictly between $-36.67$ pp and $-34.33$ pp.

\section{Annotation Calibration, Sensitivity, and Failure Diagnostics}
\label{app:math-diagnostics}

\begin{table}[tb]
    \centering
    \footnotesize
    \renewcommand{\arraystretch}{1.14}\setlength{\tabcolsep}{4pt}
    \begin{tabularx}{\columnwidth}{@{}Xrrrr@{}}
        \toprule
        \textbf{Model} & \textbf{Ret.} & \textbf{Trunc.} & \textbf{Uncl.} & \textbf{Sev.\ Rep.} \\
        \midrule
        Official           & 600 & 233 & 228 & 2 (0.9\%) \\
        Post-Tagged        & 600 & 446 & 437 & 4 (0.9\%) \\
        Post-Untagged      & 600 & 436 & 431 & 6 (1.4\%) \\
        Base-Tagged (sub.) & 317 & 173 & 142 & 16 (9.2\%) \\
        Base-Untagged      & 600 & 373 & 282 & 32 (8.6\%) \\
        Base+MMLU-Pro               & 599 & 528 & 502 & 33 (6.3\%) \\
        \bottomrule
    \end{tabularx}
    \caption{Returned trajectories (\textbf{Ret.}), truncations (\textbf{Trunc.}), unclosed \texttt{<think>} (\textbf{Uncl.}), and severe strict 40-token-window repetition (\textbf{Sev.\ Rep.}, $>50\%$ full or tail-2,048 overlap; denominator = audited truncated trajectories). Full Base-Tagged evaluation covers 600 slots (Table~\ref{tab:m1-full}); the 317-slot subset row (\textbf{sub.}) reflects the retained audit pool. Between Post-Tagged and Post-Untagged, overall truncation differs by $-1.7$ pp and severe repetition by $+0.3$ pp.}
    \label{tab:rep-audit}
\end{table}

\begin{table*}[t]
    \centering
    \footnotesize
    \renewcommand{\arraystretch}{1.15}\setlength{\tabcolsep}{5pt}
    \begin{tabularx}{\textwidth}{@{}p{0.24\textwidth}p{0.16\textwidth}X@{}}
        \toprule
        \textbf{Dimension} & \textbf{Evaluator / Scope} & \textbf{Operational Definition} \\
        \midrule
        Answer \& Joint Derivation & GPT-6.1-Terra (complete outputs) & Checks final answer equivalence against the reference solution and separately verifies that the full derivation has no critical logical, geometric, or algebraic errors (\textbf{Ans.+Deriv.\ Joint}). \\
        Initial Actual Strategy & Sol primary, Astra audit (all visible) & First substantive mathematical method executed in the trajectory: \textbf{Synthetic} (auxiliary lines, angle chasing, similarity/congruence, circle theorems) vs.\ \textbf{Coordinate} (axes/origin placement, vertex coordinates, analytic equations) vs.\ \textbf{Mixed/Unknown}. Evaluated on all visible outputs, including truncated ones. \\
        Completed Final Method & Sol primary, Astra audit (complete) & Primary method actually used to derive the final answer in format-complete outputs (\texttt{</think>} closed with final answer). \\
        Strategy Fallback & Sol primary, Astra audit (all visible) & Trajectory initiates one method, stalls or encounters difficulty, abandons it, and switches to the other method (e.g., \textbf{geo$\to$coord fallback}) to pursue the solution. \\
        Method Integration & Sol primary, Astra audit (all visible) & Trajectory substantively combines synthetic geometric steps and coordinate algebra within one unified derivation rather than abandoning one for the other. \\
        Cross-Strategy Verification & Sol primary, Astra audit (all visible) & Model completes a solution under one primary method and invokes the second method solely to double-check an already obtained result. \\
        \bottomrule
    \end{tabularx}
    \caption{Operational grading and strategy-annotation rubric for Euclidean geometry trajectories (Tables~\ref{tab:m2}, \ref{tab:m3-budget}, \ref{tab:m1-full}, and~\ref{tab:m2-calibration}), using GPT-6.2-sol (Sol) as primary annotator and GPT-6.2-Astra (Astra) for audits. Annotators cite numbered verbatim span IDs from segmented trajectories for every decision.}
    \label{tab:math-rubric}
\end{table*}

\paragraph{Two-sample scheduling, mid-proof continuation, and truncation diagnostics.}
Under two-sample scheduling across the 200 geometry problems (Table~\ref{tab:m3-budget}), Mixed (one synthetic tag plus one coordinate tag) reaches 25.25\% Joint Pass@2 and 1.25\% Dual Cov.@2 unconstrained (mean 115,762 tokens per problem), trailing Unlabeled by $-5.25$ pp and Coordinate-only by $-4.25$ pp.
Under a shared 64K token budget per problem, Mixed falls behind both Unlabeled and Coordinate-only by $-10.50$ pp while adding only $+0.50$ pp in dual-strategy coverage ($+1.25$ pp unconstrained).

For the mid-proof continuation test, we screened 107 trajectories (94 problems) where Sol and Astra agreed on a synthetic start and pinpointed the switch to coordinates at the same span, sampled 40 candidates, drafted synthetic repairs for 16 via Sol, and kept the 11 independently approved by Astra.
For each of the 11 cases, we draw four continuations under four matched conditions sharing the exact same prefix, seeds, and 65,536-token cap (44 continuations per condition, 176 total, of which 133 truncate): Free continuation resumes directly from the pre-switch prefix; Prompted continue geometry appends an instruction to stay with synthetic geometry; Local repair + continue geometry fixes the stalled synthetic step before continuing; and Switch to coordinate explicitly asks to switch to coordinates.
Joint passes are 5/44 under Free continuation (9 complete, 0 pure synthetic), 4/44 under Prompted continue geometry (11 complete, 0 pure synthetic), 7/44 under Local repair + continue geometry (9 complete, 1 pure synthetic; $+6.8$ pp over Prompted continue geometry, $+2.3$ pp in pure synthetic), and 5/44 under Switch to coordinate (14 complete; $0.0$ pp vs.\ Free).

\begin{table}[tb]
    \centering
    \footnotesize
    \renewcommand{\arraystretch}{1.14}\setlength{\tabcolsep}{4pt}
    \begin{tabularx}{\columnwidth}{@{}Xrr@{}}
        \toprule
        \textbf{Calibration / Audit Dimension} & \textbf{Agreement} & \textbf{Cohen's $\kappa$} \\
        \midrule
        \multicolumn{3}{@{}l@{}}{\textit{36-trajectory independent calibration (Sol vs.\ Astra)}} \\
        \quad First actual strategy              & 30/36  & 0.67 \\
        \quad Completed final method             & 17/18  & --- \\
        \quad Strategy fallback occurred         & 34/36  & 0.88 \\
        \quad Method integration occurred        & 33/36  & 0.83 \\
        \quad Cross-strategy verification only   & 33/36  & 0.83 \\
        \midrule
        \multicolumn{3}{@{}l@{}}{\textit{Post-Tagged audit pools (Sol vs.\ Astra)}} \\
        \quad Random stratum: first strategy     & 64/65  & 0.970 \\
        \quad Random stratum: geo$\to$coord fallback & 57/65  & 0.751 \\
        \quad Hard-case pool: first strategy     & 325/345 & 0.873 \\
        \quad Hard-case pool: geo$\to$coord fallback & 288/345 & 0.557 \\
        \bottomrule
    \end{tabularx}
    \caption{Inter-annotator calibration and audit agreement between GPT-6.2-sol (Sol) and GPT-6.2-Astra (Astra). Of the 6 initial-strategy calibration disagreements, 5 were labeled coordinate by Sol and synthetic geometry by Astra (1 reverse). Stratified random initial-strategy agreement is 65/68 on Official and 60/64 on Post-Untagged.}
    \label{tab:m2-calibration}
\end{table}

\begin{figure*}[t]
    \centering
    \includegraphics[width=\textwidth]{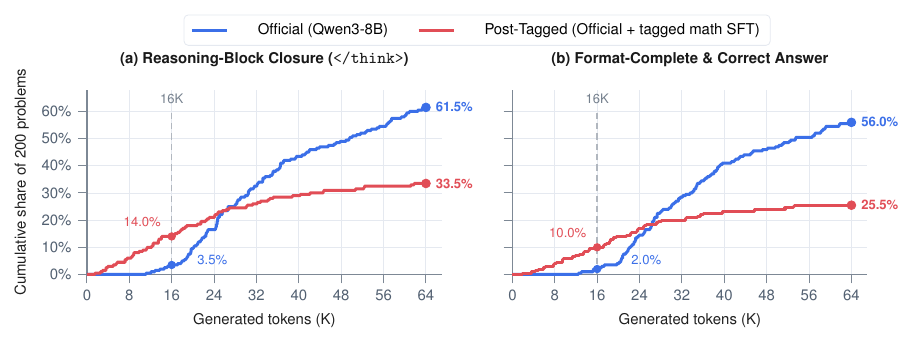}
    \caption{Cumulative reasoning-block closure (\texttt{</think>}, left) and format-complete correct answers (right) versus generated tokens across the 200 unlabeled Euclidean geometry problems (with \texttt{<think>} prefilled). Post-Tagged finishes more easy problems by 16K tokens, but stalls beyond 24K and falls far behind Official by the 64K budget cap.}
    \label{fig:math-think-timeline}
\end{figure*}

Figure~\ref{fig:math-think-timeline} tracks when models close \texttt{</think>} and reach complete correct answers across generation budgets on the 200 unlabeled geometry problems, explaining why Post-Tagged truncates so often.
Post-Tagged finishes more easy problems early by 16K tokens (28 vs.\ 7 closures for Official, $+10.5$ pp; 20 vs.\ 4 complete and correct), but stalls afterward and finishes far fewer problems by 64K (67 vs.\ 123 closures, $-28.0$ pp; 51 vs.\ 112 complete and correct), adding only 39 closures after 16K compared with 116 for Official.
This 64K completion drop affects both starting methods: synthetic starts drop from 61/102 (59.8\%) to 20/85 (23.5\%) and coordinate starts drop from 62/98 (63.3\%) to 47/114 (41.2\%); on same-problem pairs with matching methods in the first 4K tokens, closure falls by $-29.7$ pp across 64 synthetic pairs and $-32.9$ pp across 76 coordinate pairs.

Table~\ref{tab:rep-audit} checks whether these truncations are caused by degenerate token-repetition loops (flagging trajectories where over 50\% of 40-token windows repeat across the full output or its last 2,048 tokens).
Between Official and Post-Tagged, severe repetition rises by only $+0.33$ pp (2 extra trajectories), whereas non-repetitive truncations jump by $+35.17$ pp (211 extra trajectories).
As an additional check on whether mixing general non-math data prevents Base-initialized truncation, we also evaluated an auxiliary Base+MMLU-Pro \citep{wang2024mmlupro} run trained on the 6,585 tagged geometry trajectories plus 21,652 untagged non-quantitative MMLU-Pro trajectories (5 epochs, 1,105 steps, batch size 128, peak LR $4\times 10^{-5}$ to $4\times 10^{-6}$).
High truncation persisted on geometry (528/599 truncated, 65 complete, 22 answer-correct, 14 joint-correct, with 20 coordinate, 4 synthetic, and 2 mixed among unlabeled completions), confirming that narrow math-only SFT is not the sole cause of unclosed reasoning from Base weights.

\paragraph{Annotation rubric, calibration, and robustness checks.}
Each geometry trajectory is divided into numbered text spans so annotators can cite exact span IDs for every judgment, using the grading and strategy criteria defined in Table~\ref{tab:math-rubric}.
Importantly, strategy labels reflect the mathematical steps actually carried out rather than opening remarks, and both wrong complete answers and truncated trajectories remain in the initial-strategy and fallback counts.
Table~\ref{tab:m2-calibration} reports inter-annotator agreement and Cohen's $\kappa$ \citep{cohen1960coefficient} between Sol and Astra on both the 36-trajectory calibration set and the full audit subsets, showing high initial-strategy agreement on random samples (64/65, $\kappa=0.970$) and hard cases (325/345, $\kappa=0.873$).
Table~\ref{tab:m2-n0-n3} shows the full Official-to-Post-Tagged decomposition across all three prompt types and confirms that the larger completion-selection shift holds under all three Sol/Astra annotation conventions ($+15.9$ to $+17.2$ pp).
Under synthetic-geometry tags, switches from synthetic geometry to coordinates increase from 127 to 150 trajectories (124 to 150 under Astra priority), with truncated switches rising from 48 to 133 (47 to 133 under Astra priority); under unlabeled prompts, switches decrease instead (91 to 62 under Sol; 95 to 61 under Astra priority).

\paragraph{Representative qualitative failure modes.}
Manual inspection of completed Base-Untagged trajectories illustrates why answer-only accuracy overstates valid reasoning in geometry:
(1) \textbf{Degenerate coordinate setup} (\texttt{normal-00027}, geometry tag): ignores the synthetic tag, switches to coordinates, assigns identical coordinates to adjacent square vertices $A$ and $B$, and outputs 8 instead of 12.
(2) \textbf{Algebraic slip with lucky answer} (\texttt{normal-00044}, coordinate tag): outputs the correct answer 5, but reduces $3(6-x-y)=3$ to $6-x-y=3$ (instead of 1), substitutes $x+y=5$, and invokes an unproven identity $uv=6$.
(3) \textbf{Sign error masked by cancellation} (\texttt{normal-00061}, unlabeled): obtains the correct chord length $7\sqrt{2}$ after explicitly noting a point lies on the negative side of $BC$, yet equates the signed distance directly to a positive inradius before making a second cancellation error.

\end{document}